%% file: main.tex
\pdfoutput=1
\documentclass[11pt]{cambrian}

\usepackage[most]{tcolorbox}
\usepackage{float}
\usepackage{placeins}
\usepackage{multirow}
\usepackage{makecell}
\usepackage{longtable}
\usepackage{listings}
\usepackage{tikz}
\usepackage[varqu,varl,scaled=0.95]{zi4}
\usepackage[capitalize,noabbrev]{cleveref}

\input{macros}

\hypersetup{
  colorlinks=true,citecolor=hpteal,linkcolor=hppurple,urlcolor=bluelink,
  pdftitle={The Harness: One Agent Harness for Anything that Acts},
  pdfauthor={Sihan Xu, Zilin Wang, Hui Shen, Zhengjie Xu, Weiyang Jin,
    Yuwei Niu, Ye Li, Jiechen Zhang, Yinpei Dai, Yunhao Luo, Wenhao Chai,
    Xuweiyi Chen, Ziwei Liu, Stella X. Yu}
}
\setcitestyle{authoryear,round}

\renewcommand{\internalonly}{The Harness.}
\renewcommand{\copyrightext}{\footerfont\textcopyright\,\the\year{} The Harness.}
\newcommand{\harnessgithub}{\raisebox{-1.5pt}{\includegraphics[height=1.05em]{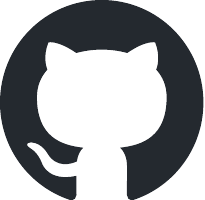}}}
\newcommand{\harnessheaderbox}[1]{%
  \raisebox{\dimexpr(9.5mm-\height)/2\relax}[9.5mm][0pt]{#1}%
}
\newcommand{\harnessheaderlogos}{%
  \raisebox{-1.2pt}{%
    \harnessheaderbox{\includegraphics[height=9.5mm]{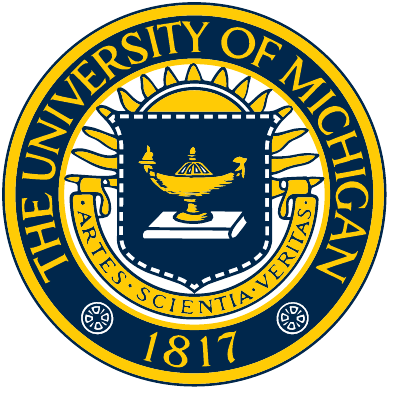}}%
    \hspace{6pt}%
    \harnessheaderbox{\includegraphics[height=7.2mm,width=21mm,keepaspectratio]{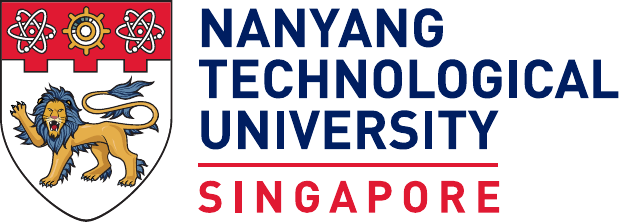}}%
    \hspace{6pt}%
    \harnessheaderbox{\includegraphics[height=6mm,width=21mm,keepaspectratio]{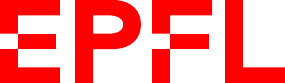}}%
    \hspace{6pt}%
    \harnessheaderbox{\includegraphics[height=9.5mm]{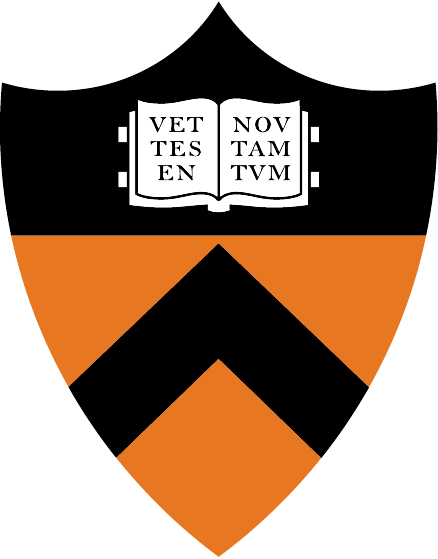}}%
    \hspace{6pt}%
    \harnessheaderbox{\includegraphics[height=9.5mm]{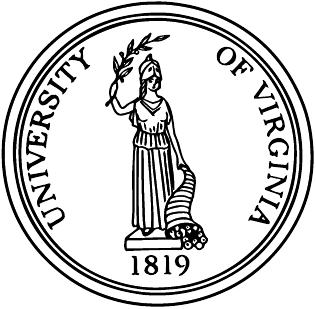}}%
    \hspace{6pt}%
    \harnessheaderbox{\includegraphics[height=7.2mm,width=24mm,keepaspectratio]{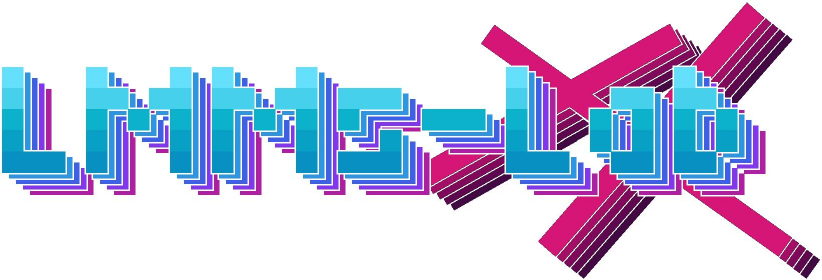}}%
  }%
}
\fancypagestyle{firststyle}{%
  \fancyhf{}%
  \fancyhead[R]{\harnessheaderlogos\hspace*{6pt}}%
  \fancyfoot[L]{%
    \ifdefined\correspondingauthor
    \if\relax\the\correspondingauthor\relax
    \else \footerfont {*\the\correspondingauthor \\} \fi
    \else \fi
  }%
  \renewcommand{\headrulewidth}{1pt}%
  \renewcommand{\footrulewidth}{1pt}%
  \renewcommand{\headrule}{\color{gray}\hrule height \headrulewidth width\headwidth \vskip-\headrulewidth}%
  \renewcommand{\footrule}{\textcolor{gray}{\hrule height \footrulewidth width\headwidth}}%
}

\renewcommand\Affilfont{\normalfont\fontsize{10}{13}\selectfont}
\makeatletter
\renewcommand\AB@affilsepx{\protect\\\protect\Affilfont}
\makeatother

\title{The Harness: One Agent Harness for Anything that Acts}

\author[1,6,*]{Sihan Xu}
\author[1,*]{Zilin Wang}
\author[1,6,*]{Hui Shen}
\author[1,*]{Zhengjie Xu}
\author[6,*]{Weiyang Jin}
\author[2,6]{Yuwei Niu}
\author[1]{Ye Li}
\author[3]{Jiechen Zhang}
\author[1]{Yinpei Dai}
\author[1]{Yunhao Luo}
\author[4]{Wenhao Chai}
\author[5]{Xuweiyi Chen}
\author[2,6]{Ziwei Liu}
\author[1]{Stella X. Yu}
\affil[1]{University of Michigan}
\affil[2]{Nanyang Technological University}
\affil[3]{EPFL}
\affil[4]{Princeton University}
\affil[5]{University of Virginia}
\affil[6]{LMMs-Lab}
\affil[*]{Equal contribution}

\begin{abstract}
Agents that act from pixels, whether they move a robot arm or operate desktop applications, are usually built around one model in one role: a trained action model maps observations to actions, or a foundation model is asked for every action. Trained models are skilled and fast but narrow; foundation models are general but slow, costly, and unsafe when every action waits on them. We present \ours{}, an open platform in which one harness turns a foundation model into a policy for any embodiment. Every decision is ordered code, then learned policy, then language model: the model writes programs that perceive, act, and check their own results; programs call learned action models as bounded skills; agent-written guards react at every step without querying the model; and a fixed shield checks every command. Models, skills, tools, embodiments, and benchmarks enter through configuration. In its \maxmode{} setting, \ours{} reaches \textcolor{hpteal}{\textbf{72.12 Score}} (\textcolor{hpteal}{\textbf{64.58\% SR}}) across all 34 non-Open RoboDojo tasks in four dimensions using compiled skill programs with SAM~3 perception and joint control, and achieves \textcolor{hpteal}{\textbf{59.4\%}} success on OSWorld (\textcolor{hpteal}{\textbf{+13.0\,pp}} over 46.4\% for the GUI policy alone). In Minecraft, starting from an empty inventory on an unseen seed with zero game commands, \ours{} defeats the Ender Dragon in a single run in \textcolor{hpteal}{\textbf{46\,min 02\,s}} with \textcolor{hpteal}{\textbf{zero deaths}}, with its reflex tree responding in \textcolor{hpteal}{\textbf{0.001\,s}} median against 2.25\,s for a median model reply.
\end{abstract}


\begin{document}
\maketitle
\pagestyle{fancy}

\begin{center}
  \vspace{0.25em}
  \renewcommand{\arraystretch}{1.35}
  \setlength{\tabcolsep}{0pt}
  \begin{tabular}{r@{\hspace{0.5em}}l@{\hspace{0.9em}}l}
    \harnessgithub{} & \textbf{Code} &
      \href{https://github.com/EvolvingLMMs-Lab/the-harness}{\texttt{github.com/EvolvingLMMs-Lab/the-harness}}\\
  \end{tabular}
  \vspace{0.55em}
\end{center}

\input{sections/teaser}
\input{sections/01_introduction}
\input{sections/02_related_work}
\input{sections/03_method}
\input{sections/04_experiments}
\input{sections/05_limitations}
\input{sections/06_conclusion}

\bibliographystyle{plainnat}
\bibliography{references}

\appendix
\input{sections/appendix_details}
\input{sections/appendix_platform}

\end{document}

%% file: macros.tex
\definecolor{hpink}{HTML}{111418}
\definecolor{hpmute}{HTML}{6B7280}
\definecolor{hpdim}{HTML}{A3A9B1}
\definecolor{hpamber}{HTML}{FBB117}
\definecolor{hpamberink}{HTML}{9A6200}
\definecolor{hpambersoft}{HTML}{FFF3D6}
\definecolor{hpblue}{HTML}{2F5BD3}
\definecolor{hppanel}{HTML}{F7F2F6}
\definecolor{hpstr}{HTML}{9D1172}
\definecolor{hpteal}{HTML}{CB1982}
\definecolor{hppink}{HTML}{FF2C96}
\definecolor{hpbrown}{RGB}{139,94,75}
\definecolor{hpgold}{RGB}{176,141,87}
\definecolor{hppurple}{HTML}{750E63}
\definecolor{bluelink}{HTML}{9D1172}
\definecolor{bestrow}{HTML}{FCE8F3}

\newcommand{\ours}{The Harness}
\newcommand{\fast}{Fast}
\newcommand{\maxmode}{Max}
\newcommand{\cmark}{\textcolor{hpink}{\ding{51}}}
\newcommand{\xmark}{\textcolor{hpdim}{\ding{55}}}
\DeclareRobustCommand{\hmark}{\tikz[baseline=-0.6ex]{\draw (0,0) circle (0.55ex); \fill (0,-0.55ex) arc (-90:90:0.55ex) -- cycle;}}
\newcommand{\code}[1]{\texttt{#1}}

\newcommand{\thinparagraph}[1]{\vspace{0.65em}\noindent\textbf{#1}\enspace}
\newcommand{\finding}[2]{%
  \vspace{0.55em}
  \begin{tcolorbox}[
    enhanced jigsaw,breakable,
    colback=hppink!6,colframe=hpteal!85!black,
    boxrule=0.35pt,leftrule=1.6pt,arc=1.2pt,boxsep=0pt,
    left=7pt,right=7pt,top=4.5pt,bottom=4.5pt,
    before skip=4pt,after skip=8pt
  ]
    \noindent\textbf{\textit{Finding #1.}}~#2
  \end{tcolorbox}
}

\renewcommand{\arraystretch}{1.15}
\newcommand{\oursrow}{\rowcolor{bestrow}}
\newcolumntype{O}{>{\columncolor{bestrow}}c}
\newcolumntype{Y}{>{\raggedright\arraybackslash}X}
\newcolumntype{L}[1]{>{\raggedright\arraybackslash}p{#1}}
\lstdefinestyle{hp}{
  basicstyle=\ttfamily\footnotesize,
  columns=fullflexible, keepspaces=true, upquote=true, showstringspaces=false,
  breaklines=true, breakatwhitespace=true, breakindent=1.5em,
  postbreak=\mbox{\textcolor{hpdim}{$\hookrightarrow$}\space},
  backgroundcolor=\color{hppanel}, frame=single, framerule=0pt, rulecolor=\color{hppanel},
  framesep=4.5pt, xleftmargin=4.5pt, xrightmargin=4.5pt, aboveskip=8pt, belowskip=6pt,
  commentstyle=\color{hpmute}, stringstyle=\color{hpstr}, keywordstyle=\bfseries\color{hpink},
}
\lstdefinelanguage{hpPython}{
  morekeywords={def,return,for,in,if,else,elif,while,lambda,and,or,not,import,from,as,with,True,False,None},
  morekeywords=[2]{Observation,Mask,Pose,Path,Trace,GraspCandidate,ObjectEstimate,PolicyInfo,Prediction,
    MemoryEntry,Guard,list,tuple,dict,str,float,int,bool},
  morekeywords=[3]{get_observation,segment_text,segment_point,point_to,localize,query_vlm,transform,plan_grasp,
    move_eef,move_joints,plan_path,open_gripper,close_gripper,list_policies,run_policy,predict_future,on,recall,
    when,watch,run_controller,clear_guards,locate,start,pick,place},
  keywordstyle=[2]\color{hpblue}, keywordstyle=[3]\color{hpamberink}\bfseries,
  sensitive=true, morecomment=[l]{\#}, morestring=[b]", morestring=[b]',
  literate={->}{{\textcolor{hpmute}{->}}}2,
}
\lstdefinelanguage{hpToml}{
  morekeywords={true,false}, sensitive=true, morecomment=[l]{\#}, morestring=[b]",
  emph={main,vlm,client,shield,xpolicylab,groups,weights}, emphstyle=\color{hpblue}\bfseries,
}
\lstdefinelanguage{hpTrace}{
  morekeywords={HIGH}, morekeywords=[2]{LOW}, morekeywords=[3]{REACT}, morekeywords=[4]{SHIELD},
  keywordstyle=\bfseries\color{hpink}, keywordstyle=[2]\bfseries\color{hpblue},
  keywordstyle=[3]\bfseries\color{hpamberink}, keywordstyle=[4]\bfseries\color{hpmute}, sensitive=true,
}

%% file: sections/teaser.tex
\begin{figure}[t]
\centering
\includegraphics[width=\linewidth]{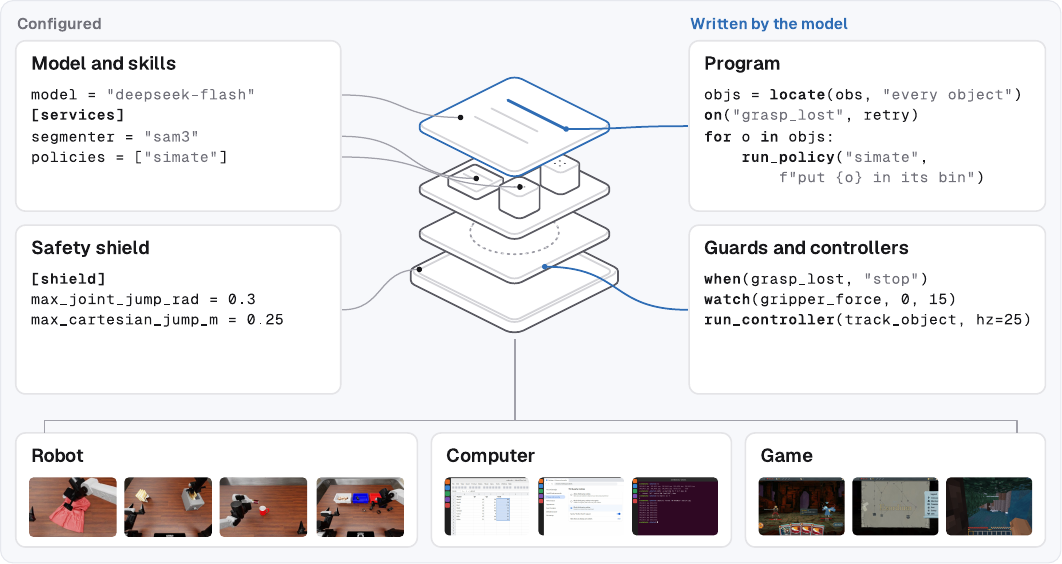}
\caption{\textbf{The Harness lets a coding agent program a layered policy.} Configuration supplies the language model, skills (low code tiles and tall dotted learned-policy pillars), and embodiment-specific fixed shield on the left; model-written programs compose those skills, while guards and controllers react without model calls on the right, using the same stack on robots, computers, and games.}
\label{fig:teaser}
\end{figure}

%% file: sections/01_introduction.tex
\section{Introduction}
\label{sec:intro}
Agents that act from pixels are being built along two routes, on robots and on computers alike. The first trains an action model end to end: vision-language-action (VLA) models for manipulation~\citep{brohan2023rt2,kim2024openvla,black2024pi0,pi2025pi05} and GUI action models for computer use~\citep{qin2025uitars,wang2025opencua}. The second puts a frontier foundation model in the loop and asks it for every action: end-effector targets on a robot~\citep{liang2023cap,jia2026agentpolicy,zhang2026roboprobe}, clicks and keystrokes on a computer~\citep{xie2024osworld,agashe2025agents2}. The routes fail in opposite ways (Fig.~\ref{fig:paradigms}). On RoboDojo~\citep{chen2026robodojo}, which evaluates both kinds of robot policy under one protocol, a frontier model that chooses end-effector targets leads every trained policy on open-ended tasks, yet scores 12.7 on precision tasks and 21.5 on long-horizon tasks, against 43.0 and 57.8 for the strongest trained policies, and its evaluation on physical robots was halted after it repeatedly issued unsafe actions~\citep{zhang2026roboprobe}. On a computer, a trained GUI model acts in a fraction of a second but only within the applications and tasks it was trained on, while a frontier model queried for every click pays a model call, seconds of latency, and its price at every step.

\input{sections/paradigms}

We argue that this split is architectural. Control systems have long been organized into layers that run at different rates: a deliberative layer that decides what to do, a sequencing layer that executes skills, and a reactive layer that closes fast feedback loops~\citep{firby1989rap,bonasso1997three,gat1998three}. A foundation model that selects every action collapses these layers into the deliberative one, so every correction waits for a model call. A trained action model has no deliberative layer, and its skills end where its training data ends. Classical layered systems were robust but not general, because engineers wrote every layer for every task. What has changed is that frontier models are now capable coding agents~\citep{wang2024codeact,yang2024sweagent,wang2025openhands}: an agent at the top of the hierarchy can write the programs the lower layers run and the guards that react on its behalf, and call a learned policy wherever its own code falls short. On a computer, code is often the shortest path of all: one shell command or file edit replaces dozens of clicks~\citep{song2025coact,zhang2025ufo2}.

Software agents also show how such systems become useful to a field. OpenHands~\citep{wang2025openhands} made coding agents comparable and extensible by turning them into an open platform in which models, tools, and benchmarks are interchangeable. Agent systems that act from pixels are instead built around one model and one embodiment (Tab.~\ref{tab:comparison}). Robot agents write code but cannot call learned policies, or call a VLA only from a fixed vocabulary, and few react without querying the model. Computer-use agents combine code with GUI actions but never act in the physical world. None runs on both robots and computers.

\ours{} (Fig.~\ref{fig:teaser}) places a coding agent at the top of a three-layer hierarchy and orders every decision as \emph{code, then learned policy, then language model}. At the high level, the agent reads the instruction, inspects what it sees, writes a program, and checks the outcome. At the low level, the program composes bounded skills: analytic perception and control (segmentation, grasp and motion planning on a robot; shell commands, file and application interfaces, and the accessibility tree on a computer), agent-written helpers, and learned VLA, world-action, or GUI action models, each limited in duration, scope, and termination condition. The reactive layer runs agent-written guards and controllers at every step without querying the model, and a fixed, non-learned shield checks every command before it takes effect. Events are handled at the lowest layer that can resolve them and reach the model only when necessary.

\ours{} is a platform rather than a single policy. Language models enter through configured roles, learned policies and perception models through one service manifest each, skills and MCP tools through packages, and robots and computers through an embodiment profile. The same harness therefore runs any language model, any policy served through the XPolicyLab interface~\citep{xpolicylab2026} or an OpenAI-compatible GUI model server, and any supported embodiment: a simulated dual-arm robot and an Ubuntu desktop. Its library of notes, skills, and guards grows from development episodes and is frozen before evaluation.

\thinparagraph{One harness, two deployment tiers.}
\fast{} is the measured, low-cost default: DeepSeek V4.1 Flash plus Simate-beta, using \code{configs/default.toml}. It scores 39.59 on RoboDojo, against 33.95 for Simate-beta alone, and anchors every existing interface, model-swap, policy-swap, library, paired, and per-task comparison. \maxmode{} is the compiled skill-program ceiling (\code{HarnessTree (arx\_x5)}, XPolicyLab PR~\#266), which packages frozen Python skill programs with an external SAM~3 perception service and 14D ARX-X5 joint control (no VLA and zero runtime LLM calls). On RoboDojo (seed~3), it reaches 72.12 Score (64.58\% SR) across all 34 non-Open tasks in four dimensions, against 45.35 for \fast{} on those same four dimensions (Table~\ref{tab:tiers}). Both are deployments of one harness, not separate architectures. \maxmode{} is not the control for the ablations, and its score does not relabel any \fast{} result.

\begin{table}[htbp]
\centering
\caption{\textbf{\fast{} is measured; \maxmode{} is the compiled skill-program ceiling.} Same harness, two frozen deployments. Ablations stay on \fast{}. \maxmode{} reports seed~3 across all 34 non-Open tasks (4 dimensions; 72.12 Score / 64.58\% SR).}
\label{tab:tiers}
\footnotesize
\setlength{\tabcolsep}{3pt}
\begin{tabular*}{\columnwidth}{@{\extracolsep{\fill}}lccc@{}}
\toprule
Tier & Components & Role & RoboDojo \\
\midrule
\fast{} & DeepSeek V4.1 Flash + Simate-beta & Measured default; ablation anchor (42 tasks) & 39.59 \\
\maxmode{} & Compiled skill programs + SAM~3 (joint) & Compiled skill ceiling (34 non-Open, s3) & 72.12 (64.58\% SR) \\
\bottomrule
\end{tabular*}
\end{table}

We make three contributions. (1)~A formulation of policies that act from pixels as a foundation model plus a three-layer harness, independent of the embodiment: bounded executions, events, the reactive layer, and the shield are defined once and instantiated for robots and computers (Sec.~\ref{sec:method}). (2)~An open platform with interchangeable language models, learned action policies, skills, MCP tools, embodiments, and benchmarks (Sec.~\ref{sec:anyplatform} and App.~\ref{sec:platform}). (3)~An evaluation framework for RoboDojo in simulation and OSWorld~\citep{xie2024osworld} on a desktop, with measured results and ablations anchored to \fast{}, and a separately identified \maxmode{} ceiling (Sec.~\ref{sec:experiments}). The \fast{} comparisons measure layer contributions, swap one model or policy at a time, and test learning from past episodes.

\begin{table}[ht]
\centering
\caption{\textbf{Agent systems distribute code, learned skills, and reactive control differently.} The columns compare robot and computer-use agents (\cmark: yes; \hmark: partly; \xmark: no).}
\label{tab:comparison}
\footnotesize
\setlength{\tabcolsep}{2pt}
\resizebox{\linewidth}{!}{%
\begin{tabular}{@{}lccccccc@{}}
\toprule
System & \makecell{Agent\\writes its\\own code} & \makecell{Agent calls\\learned action\\policies} & \makecell{Reactions\\without\\LLM calls} & \makecell{Hard safety\\limits on\\every command} & \makecell{Operates\\computers} & \makecell{Evaluated\\on public\\benchmarks} & \makecell{Learns\\from past\\episodes} \\
\midrule
\multicolumn{8}{@{}l}{\emph{Robot agents}} \\
CaP-X~\citep{fu2026capx}                     & \cmark & \xmark & \xmark & \xmark & \xmark & \cmark & \hmark \\
Harness VLA~\citep{zhang2026harnessvla}      & \xmark & \cmark & \hmark & \xmark & \xmark & \cmark & \cmark \\
Show-Harness~\citep{chen2026showharness}     & \xmark & \xmark & \xmark & \hmark & \xmark & \hmark & \xmark \\
RoboProbe~\citep{zhang2026roboprobe}         & \xmark & \xmark & \xmark & \xmark & \xmark & \cmark & \xmark \\
ASPIRE~\citep{lu2026aspire}                  & \cmark & \xmark & \xmark & \xmark & \xmark & \cmark & \cmark \\
Agent as Policy~\citep{jia2026agentpolicy}   & \cmark & \xmark & \xmark & \cmark & \xmark & \xmark & \hmark \\
GaP~\citep{chen2026gap}                      & \hmark & \cmark & \hmark & \xmark & \xmark & \hmark & \cmark \\
Zetta~\citep{ding2026zetta}                  & \hmark & \cmark & \cmark & \xmark & \xmark & \cmark & \cmark \\
Pigey~\citep{galanti2026pigey}               & \xmark & \cmark & \xmark & \xmark & \xmark & \cmark & \xmark \\
RoboClaw~\citep{li2026roboclaw}              & \xmark & \cmark & \xmark & \hmark & \xmark & \xmark & \cmark \\
\midrule
\multicolumn{8}{@{}l}{\emph{Software and computer-use agents}} \\
OpenHands~\citep{wang2025openhands}          & \cmark & \xmark & \xmark & \hmark & \hmark & \cmark & \xmark \\
Cradle~\citep{tan2024cradle}                 & \cmark & \xmark & \xmark & \xmark & \cmark & \hmark & \cmark \\
Agent S2~\citep{agashe2025agents2}           & \xmark & \cmark & \xmark & \xmark & \cmark & \cmark & \hmark \\
UFO2~\citep{zhang2025ufo2}                   & \hmark & \xmark & \xmark & \hmark & \cmark & \cmark & \hmark \\
CoAct-1~\citep{song2025coact}                & \cmark & \cmark & \xmark & \xmark & \cmark & \cmark & \xmark \\
\midrule
\oursrow\textbf{\ours{} (ours)}                      & \cmark & \cmark & \cmark & \cmark & \cmark & \cmark & \cmark \\
\bottomrule
\end{tabular}}
\end{table}

%% file: sections/paradigms.tex
\begin{figure}[t]
\centering
\includegraphics[width=\linewidth]{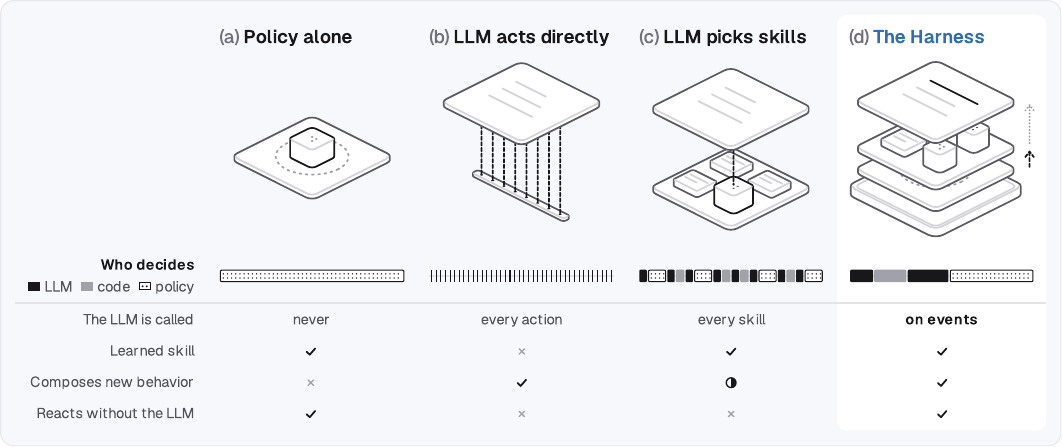}
\caption{\textbf{Writing the control layers changes when the language model must act.} (a)~A learned policy closes the loop within its training data; (b)~a language model chooses every action, so each correction waits for a call; (c)~one fixed skill per call limits composition to that vocabulary; (d)~\ours{} writes programs, skills, and guards and calls the model only on events, with the strip showing who decides over an episode (a real RoboDojo episode in d).}
\label{fig:paradigms}
\end{figure}

%% file: sections/02_related_work.tex
\section{Related Work}
\label{sec:related}
\thinparagraph{Layered control.} Reactive action packages introduced a sequencing layer between plans and control~\citep{firby1989rap}, and three-layer architectures combined a deliberator, a sequencer, and a reactive controller~\citep{bonasso1997three,gat1998three}, building on layered reactive control~\citep{brooks1986robust}. Engineers wrote each layer by hand. With language models, hierarchy returned as models that select pretrained skills~\citep{ahn2022saycan,huang2022inner} and as VLAs that split inference into a language step and an action step~\citep{belkhale2024rth,shi2025hirobot,pi2025pi05}; in both, the skills are fixed by training data. \ours{} keeps the three layers but has a coding agent write their contents, on any embodiment.

\thinparagraph{Foundation models as robot policies.} Code as Policies and its successors let language models write robot programs over perception and control APIs~\citep{liang2023cap,singh2023progprompt,huang2023voxposer,mu2024robocodex}; CaP-X benchmarks coding agents across levels of primitive abstraction~\citep{fu2026capx}, ASPIRE builds a validated skill library on it~\citep{lu2026aspire}, and Agent as Policy connects general coding agents to a real robot~\citep{jia2026agentpolicy}. Other systems let the model choose motion targets or discrete actions directly~\citep{zhang2026roboprobe,chen2026showharness,berman2026claude}, or orchestrate frozen VLAs as retryable primitives, tools, or graph nodes~\citep{zhang2026harnessvla,galanti2026pigey,li2026roboclaw,chen2026gap}; Zetta evolves code critics that monitor one VLA at action frequency~\citep{ding2026zetta}. These systems program at most the sequencing layer or select among predefined skills built around one policy; in ours, programs call any served policy as one bounded skill among others, and the agent also programs the reactive layer.

\thinparagraph{Computer-use agents.} GUI action models map screenshots to clicks and keystrokes end to end~\citep{qin2025uitars,wang2025opencua}. Agent frameworks pair a planner with such models as grounding specialists~\citep{agashe2025agents2,agashe2025agents3}, mix GUI actions with application interfaces~\citep{zhang2025ufo2}, add a programmer that acts through code~\citep{song2025coact}, or curate code skills over desktop applications~\citep{tan2024cradle}. Benchmarks evaluate them on desktop workflows~\citep{xie2024osworld}. These systems share our observation that code is often the cheapest action, but they act only on computers, query the model at every decision, and have no reactive layer or shield of their own; \ours{} applies one harness to computers and robots alike.

\thinparagraph{Behavior trees and game agents.} Behavior trees make priority-ordered reactive control modular in games and robotics~\citep{isla2005halo,colledanchise2018bt,iovino2022survey}, but are usually authored by hand. In Minecraft, skill-library agents such as Voyager~\citep{wang2023voyager} write JavaScript programs over Mineflayer~\citep{mineflayer}, yet still rely on LLM calls when hazards arise. \ours{} pairs model-written programs with a reflex behavior tree that ticks at control frequency without querying the model, across robots, desktops, and games.

\thinparagraph{Learning from experience and open agent platforms.} Skill libraries, reflection, and self-generated data improve agents and robots~\citep{wang2023voyager,shinn2023reflexion,bousmalis2023robocat,xiao2026enpire,karten2026continual}; EmbodiedEvo evolves code skills and lessons on RoboDojo~\citep{li2026embodiedevo}. We restrict learning to validated additions that are frozen before evaluation, so that their effect can be measured. In software engineering, open platforms with interchangeable models and shared benchmarks~\citep{wang2025openhands,jimenez2024swebench} made coding agents comparable; \ours{} aims to do the same for agents that act from pixels, on robots and computers.

%% file: sections/03_method.tex
\section{\ours{}}
\label{sec:method}

\subsection{Harness policies}
\thinparagraph{Policy and embodiment.}
An agent receives a language instruction $\ell$ and, at every step $t$, an observation $o_t$ of images and structured state, and must output a command $u_t$. On a robot, a step is a control tick, the state is proprioception, and the command is a joint or end-effector target. On a computer, the observation is a screenshot with, where available, the accessibility tree, and the command is a pointer or keyboard event or a shell command. A \emph{harness policy} is a pair $\pi=(M,H)$ of a pretrained foundation model $M$, whose weights are never updated, and a harness $H$ that decides when $M$ is queried, what it may do, and how its decisions become commands. Everything that distinguishes two harness policies with the same model, including the action interface, skills, reactive behavior, and memory, belongs to $H$. Nothing in $H$ is specific to an embodiment except its skills, its shield rules, and the worker that connects it to the world (Tab.~\ref{tab:embodiments}).

\thinparagraph{Bounded executions and events.}
The unit of execution is the \emph{bounded execution} $e=(\sigma,\theta,T,\Omega,\varphi)$: skill $\sigma$ runs with parameters $\theta$ for at most $T$ seconds inside scope $\Omega$ until predicate $\varphi$ holds. The scope is the part of the world the execution may affect: a workspace region on a robot; an application, a directory, or a set of web domains on a computer. Every bounded execution ends with an \emph{event} that states why it ended (completed, predicate satisfied, timeout, scope exit, guard triggered, policy stalled, or command rejected) together with a trace of what happened.

\begin{table}[t]
\centering
\caption{\textbf{Robot and computer embodiments share the same control hierarchy.} Observations, commands, skills, scopes, and shield rules change with the embodiment; layers, events, and escalation do not.}
\label{tab:embodiments}
\footnotesize
\setlength{\tabcolsep}{3pt}
\begin{tabularx}{\linewidth}{@{}lYY@{}}
\toprule
 & Robot & Computer \\
\midrule
Observation & camera images, joints, end-effector poses & screenshot, accessibility tree, window list \\
Command & joint or end-effector target per control tick & pointer, keyboard, or shell command \\
Analytic skills & segmentation, pointing, grasp and motion planning & shell, files, application interfaces, accessibility-tree queries, GUI grounding \\
Learned skills & VLA and world-action policies & GUI action models \\
Reactive guards & empty grasp, slip, stall, moving target & dialog appeared, page loading, screen unchanged \\
Scope $\Omega$ & workspace region & application, directory, web domains \\
Shield rejects & joint and workspace limits, jumps & irreversible actions outside the task's scope \\
Benchmarks & RoboDojo (simulation) & OSWorld, OSWorld 2.1 \\
\bottomrule
\end{tabularx}
\end{table}

\subsection{Code, then learned policy, then language model}
\begin{figure}[t]
\centering
\includegraphics[width=0.78\linewidth,height=0.54\textheight,keepaspectratio]{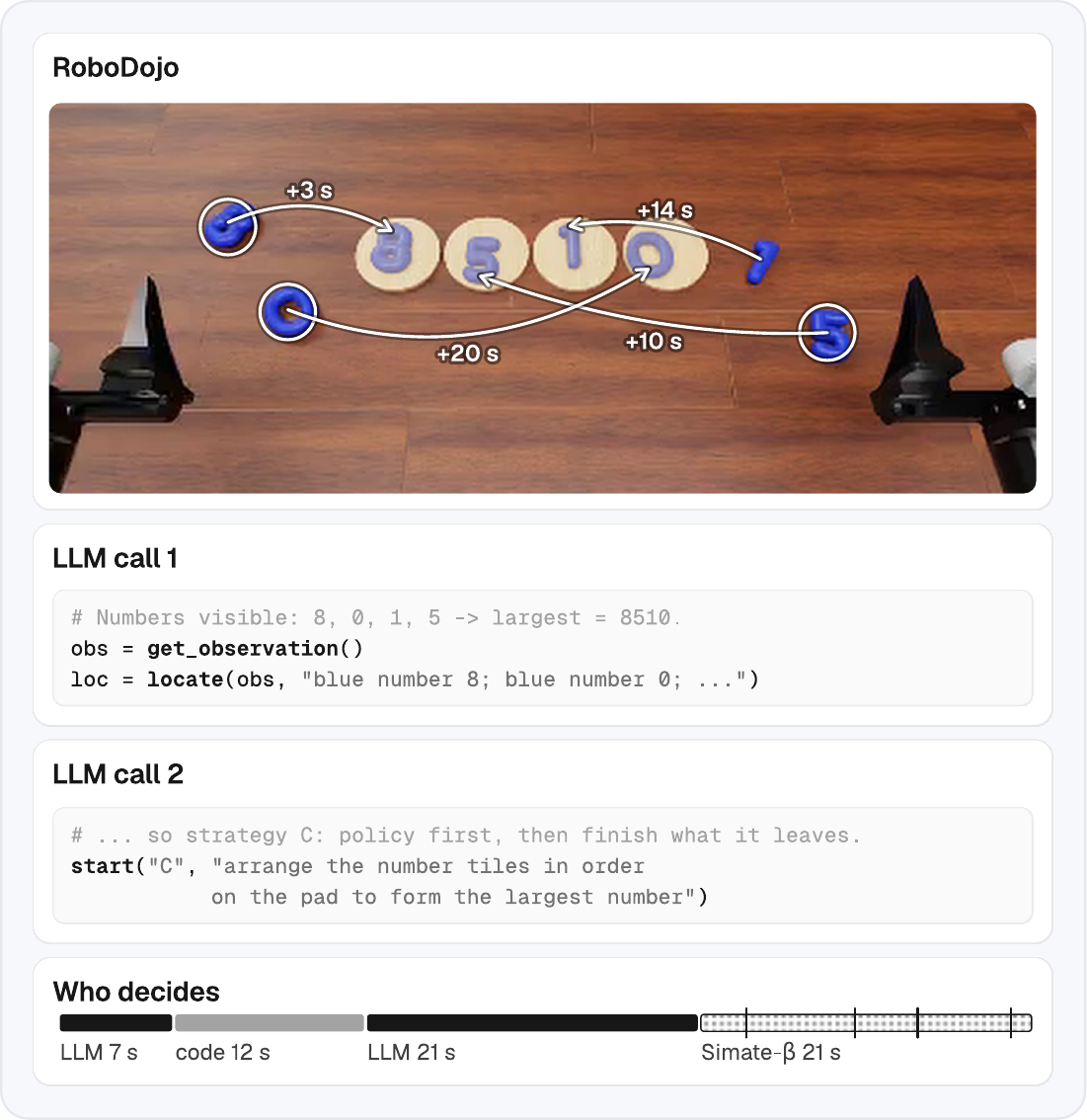}
\caption{\textbf{Two model calls solve a RoboDojo number-arrangement episode for \$0.002.} On \code{arrange\_largest\_number}, the first call reads the digits and writes a perception program (circles mark tiles found by \code{locate}), and the second hands the task to Simate-$\beta$ (arrows link tiles to pads and give placement times; faded digits show the end state); programs are model-output excerpts, and the timeline separates model/code wall time from policy robot time because simulation pauses during model calls.}
\label{fig:episode}
\end{figure}

\thinparagraph{High level.} At decision points $k=1,2,\dots$ the model receives the history $h_k$, which holds the instruction, recent images, a re-measured report of the current state, previous programs, their traces, and unresolved events, and returns a program $p_k$ (Fig.~\ref{fig:episode}). Decision points occur at the start of an episode, when a program ends, and when an event reaches the high level. The model decides what to do and how to decompose it and judges whether it succeeded, but never selects individual commands.

\thinparagraph{Low level.} A program is ordinary Python that composes bounded executions and registers \emph{handlers}, functions that respond to events without querying the model. Skills come from three sources. \emph{Analytic} skills cover what classical methods do reliably. On a robot these are segmentation~\citep{carion2025sam3}, open-vocabulary pointing by the same language model, calibrated projection, grasp planning, inverse kinematics, and collision-aware motion planning. Programs also call tools by object id, \code{locate}, \code{pick}, \code{release}, \code{transfer}, \code{push}, and \code{move\_tip}, so they do not rebuild a grasp on every episode. A separate pointer model is optional and is not used in the robot results. On a computer the analytic skills are shell commands, file and application interfaces, queries of the accessibility tree, and grounding of a described element to screen coordinates. \emph{Learned} skills cover work that is hard to program: \code{run\_policy} runs any served VLA, world-action, or GUI action model as a bounded execution, exactly as the benchmark's own client runs it, and \code{predict\_future} queries a world-action model for the outcome of candidate actions~\citep{ye2026wam}. \emph{Agent-written} skills are functions the model defines during the episode or adds to the library (Sec.~\ref{sec:learning}).

\thinparagraph{Routing and termination.}
Each learned policy comes with a capability description that says which kinds of task it does reliably, partly, or not at all, and never names benchmark tasks. From it, the first program decides whether to hand the whole task to the policy, to hand it over and finish with its own skills what the policy leaves undone, or to use its own skills only. A VLA is trained on whole tasks from the start pose with the task's own instruction, so a fresh run is allowed only from the start pose, and the runtime ends a run whose arms stall. What it cannot read stays with code: a counted press, a missing number or operator, digits arranged into the largest number, a 10\,cm lift of one named object, or sorting still objects by category. The runtime enforces that split on the instruction text, not on a task name, and rewrites a choice the other way. Every other task is handed over, and the policy then runs to the end of the episode; later motions in that program are refused. A cell that hands the task over uses the episode's remaining wall time. Any other program cell keeps a shorter limit, so a long program is stopped and the scene is checked. A GUI action model receives a sub-goal, such as a dialog to complete, and is stopped when its step budget runs out or the screen stops changing. Editing a file the program could open directly stays with code.

\thinparagraph{Reactive layer.} At every step the reactive layer evaluates active guards, computes the command from the active skill or an agent-written controller, and passes it to the shield. The model programs this layer: \code{when(predicate, action)} registers a guard that stops, holds, or raises an event, or takes an embodiment action such as opening a gripper; \code{watch(signal, low, high)} raises an event when a measured signal leaves a range; \code{run\_controller(fn, hz)} runs a feedback controller written by the model, for example visual servoing toward a moving object. Reactive code must be a pure function of the observation and its own state, may not query models or perform input and output, and must finish within a fixed per-step budget, so the layer's response time is bounded by the control period rather than by model latency.

\thinparagraph{Safety shield.} Beneath all layers, a fixed, non-learned shield runs in the worker, outside the process that executes model-written code, and checks every command, whatever its source. It rejects the commands that can only be bugs or that cannot be undone. On a robot these are malformed commands, joint positions outside their limits, end effectors outside the workspace, and jumps from the previous accepted command that no real motion makes in one control period; the simulated robot provides neither a depth occupancy map nor force sensing, so those checks are not part of this shield. On a computer they are inputs outside the screen, deletions outside the task's directory, changes to system settings, sending messages or payments, and navigation outside the allowed domains; the virtual machine or container, reset for every episode, contains everything else. The shield never shortens or alters a command: a rejected command ends the execution with its reason as an event, and every other command passes unchanged. The model cannot modify the shield.

\thinparagraph{Event escalation.} An event is first offered to the handlers of the current program and reaches the model only if none resolves it. Each decision is therefore made by the cheapest component that can make it: code first, a learned policy where learned skill is needed, and the language model for what neither resolves (Fig.~\ref{fig:paradigms}).

\subsection{Learning under a frozen protocol}
\label{sec:learning}
\thinparagraph{Validated experience.}
Each layer accumulates experience in a \emph{library}: notes on failure modes and strategies for the high level, memories that programs can recall, skills for the low level, and guards and controllers for the reactive layer. After each development episode a reflection step proposes one candidate addition from the trajectory, and the candidate enters the library only if it raises the score on other development seeds. Libraries are identified by a content hash, and the runtime refuses to run an episode if the library changed after the configuration was loaded. Learning is thus a reversible, measurable change to $H$ made before evaluation, never adaptation during it.

\begin{figure}[t]
\centering
\includegraphics[width=\linewidth]{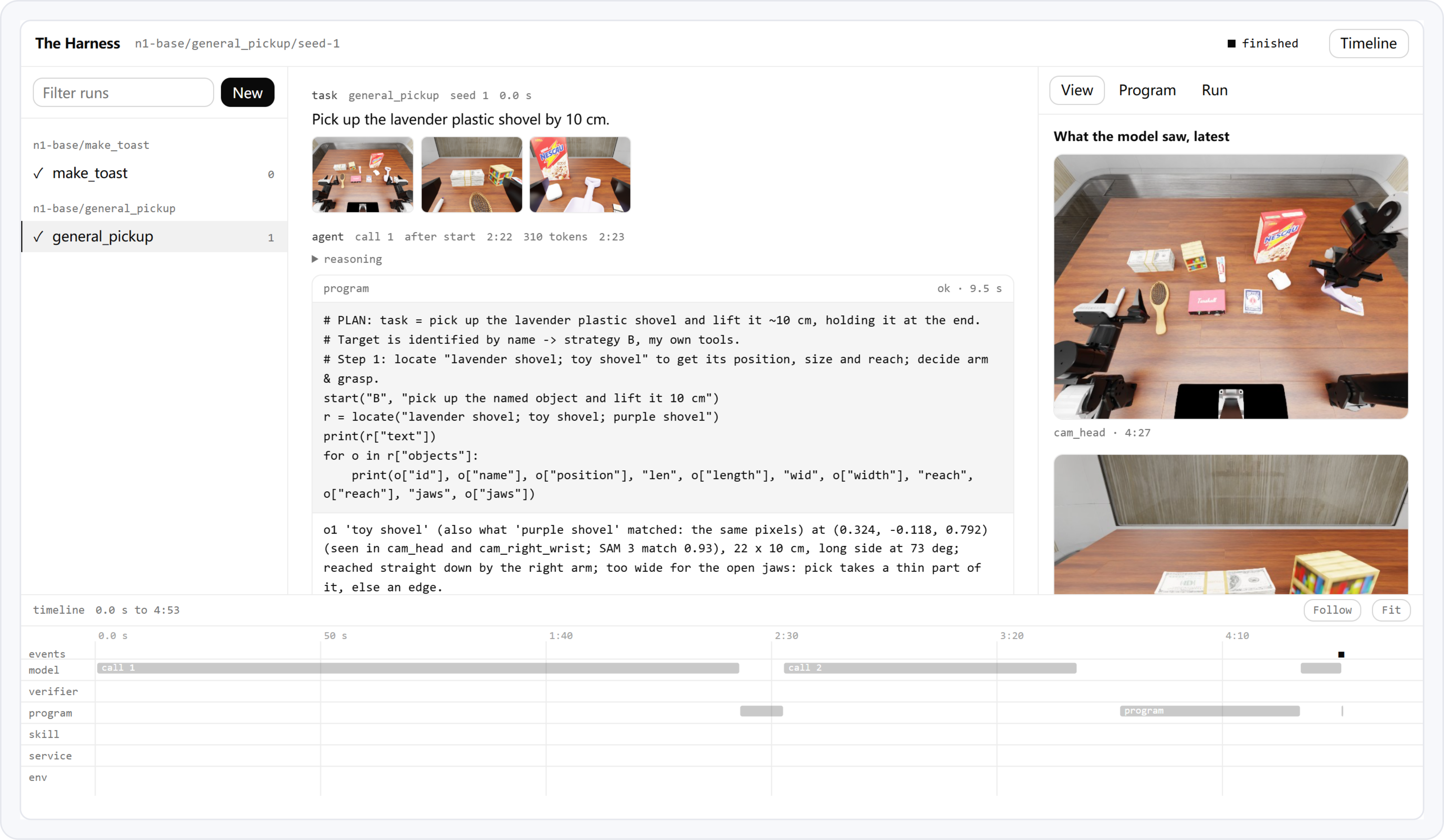}
\caption{\textbf{The interface makes each program and its outcome inspectable.} In \code{harness ui}, a recorded \code{general\_pickup} episode solved with three model calls appears between the run's episode list (left) and the model's views (right), with instructions, camera images, programs, their returns (here a SAM~3 match), and a per-layer timeline; the same page follows live runs and supports user instructions, answers, program approval, and pausing or ending an episode.}
\label{fig:gui}
\end{figure}

\subsection{Any model, any embodiment}
\label{sec:anyplatform}
\thinparagraph{Configuration as the interface.}
\ours{} separates the harness from everything it runs on, and each part is added by one file rather than by code (Fig.~\ref{fig:platform}). A model file binds language models to the roles of program writer, image question answerer, and verifier; a service manifest makes a learned policy, world-action model, perception model, or MCP tool available, so any of the more than fifty policies served through XPolicyLab~\citep{xpolicylab2026} becomes a \code{run\_policy} skill; an embodiment profile configures a robot or a computer, its worker, skills, and shield; and a worker adapter connects a benchmark while keeping its evaluation hidden from the agent. Every run records its resolved configuration and content hash. A local web interface shows every run as a conversation with a timeline of what worked when, and starts episodes that a user talks with (Fig.~\ref{fig:gui}). App.~\ref{sec:platform} gives the details.

%% file: sections/04_experiments.tex
\section{Experiments}
\label{sec:experiments}

\begin{figure}[t]
\centering
\includegraphics[width=\linewidth,height=0.52\textheight,keepaspectratio]{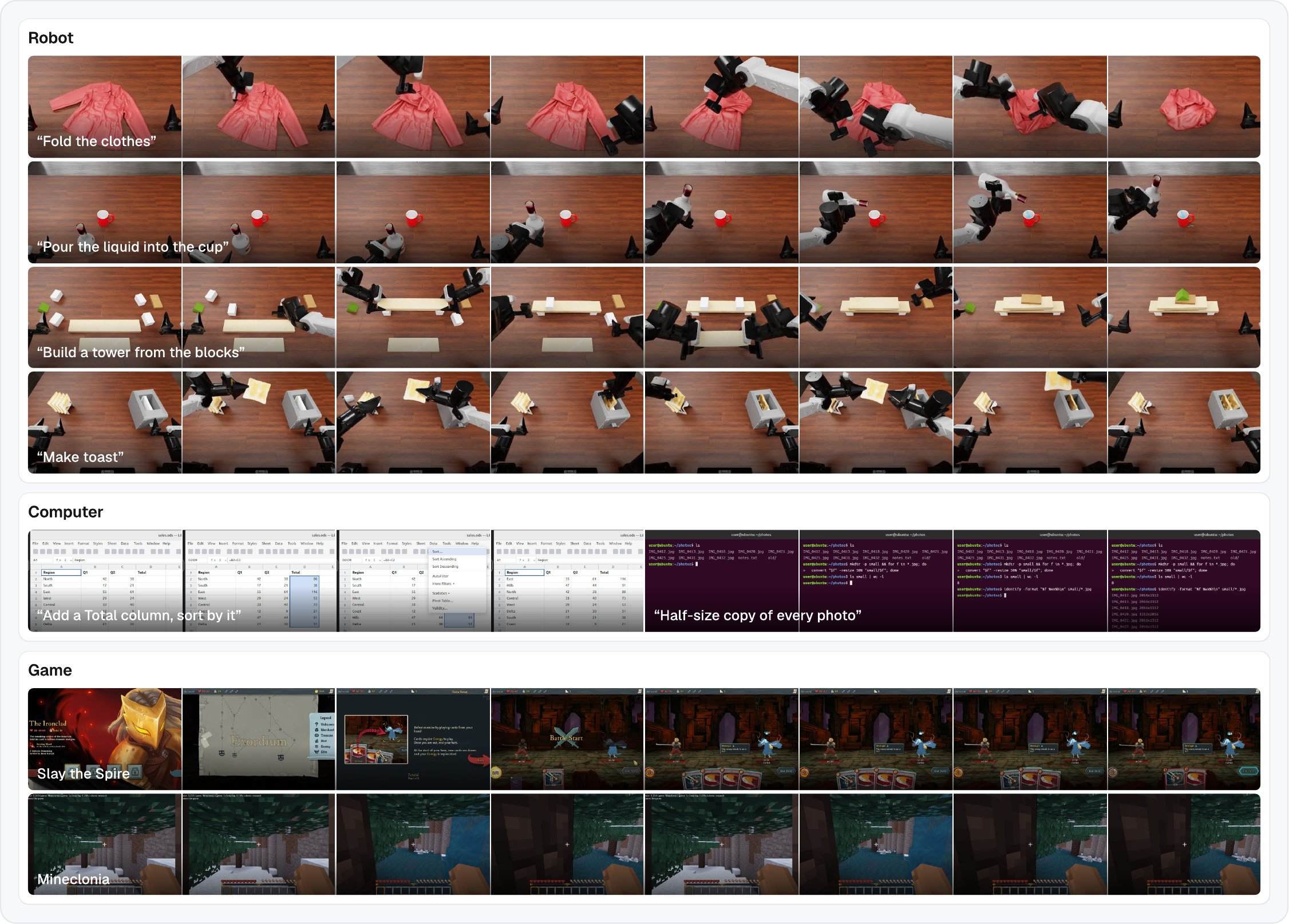}
\caption{\textbf{One harness is instantiated across embodiments.} Each row presents one episode with frames ordered from left to right; Figure~\ref{fig:minecraft-f193} shows our full-game Minecraft completion and reflex evasion sequence.}
\label{fig:rollouts}
\end{figure}

We study two deployments of one harness: the measured, low-cost \fast{} tier and the compiled skill-program \maxmode{} ceiling. The evaluation covers RoboDojo in simulation and OSWorld on an Ubuntu desktop. We ask four questions. (Q1)~Does \ours{} improve on the learned policy it wraps, and on a language model acting alone, and at what cost? (Q2)~Which layer does the work? (Q3)~Does it work with any language model and any learned policy? (Q4)~Does learning from past episodes help? Q2--Q4 are comparisons anchored to \fast{}, not ablations of \maxmode{}. We close with the reactive layer, the shield, and the cost of extending the platform. Figure~\ref{fig:rollouts} illustrates our robot and desktop embodiments.

\subsection{Setup}
\label{sec:setup}

\thinparagraph{Benchmarks.} RoboDojo~\citep{chen2026robodojo} contains 42 simulated bimanual tasks in five capability dimensions: Generalization (12 tasks), Precision (8), Long-Horizon (8), Memory (6), and Open (8), each evaluated for 50 episodes; it reports Score, the mean process reward scaled to 100, and success rate (SR), averaged without weighting over the dimensions. OSWorld-Verified~\citep{xie2024osworld} contains desktop tasks on Ubuntu across office applications, the browser, media, programming, and multi-application workflows, each checked by an execution-based evaluator; we use 361 tasks stratified over its domains, excluding tasks that need websites our servers cannot reach (App.~\ref{app:computer}). OSWorld 2.1 adds long desktop tasks scored with partial credit. Its websites are served from the release's own stack on our machine.

\thinparagraph{Protocol.} Every configuration is frozen before evaluation and recorded by content hash. The agent receives only what each benchmark hands an agent: on RoboDojo the instruction, camera images, and robot state, without depth, task names, or step limits; on OSWorld the instruction and the screenshot. Evaluators run inside the workers and their outcomes are never shown to the agent. Each episode starts from a fresh kernel and workspace, and on computers from a fresh virtual machine or container. Configurations that are compared run on the same layouts, and a library is evaluated on layouts disjoint from those it grew on. Each configuration runs once. Details are in App.~\ref{app:protocol}.

\thinparagraph{Deployments.} Unless stated otherwise, the measured system is \fast{}: \code{configs/}\allowbreak\code{default.toml}, DeepSeek V4.1 Flash for every model role at medium reasoning effort, and the public RoboDojo checkpoint of Simate-beta. Its budget is 30 calls per episode on RoboDojo and OSWorld. The computer learned policy is GUI-Owl-1.5-32B; segmentation uses SAM~3~\citep{carion2025sam3}. \maxmode{} (\code{HarnessTree (arx\_x5)}, XPolicyLab PR~\#266) packages the harness's compiled Python skill programs as an eval-only RoboDojo agent adapter over plain RGB observations, an external SAM~3 HTTP perception service, and 14D ARX-X5 joint control (Table~\ref{tab:deployments}). It uses no VLA checkpoint and zero runtime LLM calls per episode; on seed~3 across all 34 non-Open tasks it reaches 72.12 Score (64.58\% SR). A deployment uses one configuration across tasks, not a per-task deployment router.

\thinparagraph{Comparison subsets.} Q2 and Q3 use eight RoboDojo tasks, chosen from the full evaluation of our submitted agent so that a comparison can show a difference: a score between 14 and 75, no moving objects, all five dimensions, and both kinds of task, two the agent does with its own tools and six it hands to the learned policy (App.~\ref{app:subset}). The learned policy alone and the full system on this subset are the unweighted means of those eight tasks under the full protocol: Simate-beta from the leaderboard, and \ours{} from seed 0. The other rungs and the model swaps run on the same official layouts 0--7 of pack~0, 64 episodes; an episode that fails before its first step (a layout that does not settle, a simulator that hangs) is rerun or left out. On computers Q2 and Q3 use the OSWorld subset above.

\thinparagraph{Baselines.} On every benchmark the main baseline is the learned policy that \ours{} calls, run alone under the same protocol, and the second is a language model acting alone: RoboProbe's direct control~\citep{zhang2026roboprobe} on RoboDojo, and OSWorld's own prompt agent on OSWorld. Agents built on far larger language models are compared on model calls and cost per episode; the RoboDojo leaderboard comparison is in App.~\ref{app:robot}.

\subsection{One harness on robot and desktop benchmarks (Q1)}
\label{sec:main}

\begin{figure}[t]
\centering
\includegraphics[width=\linewidth]{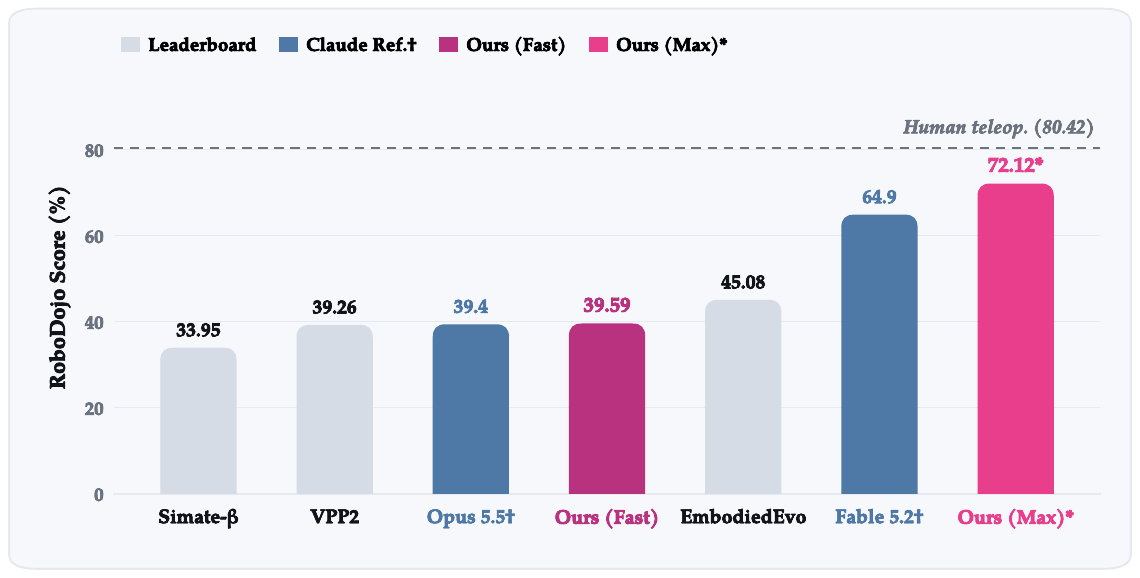}
\caption{\textbf{RoboDojo overall score comparison against trained policies, public agents, and frontier models.} \fast{} (39.59 at \$0.006/episode) lifts Simate-$\beta$ by +5.64 and matches Anthropic's reported Claude Opus~5.5 (39.4); \maxmode{} (72.12$^\ast$ across 34 non-Open tasks, 64.58\% SR, 0 runtime LLM calls) surpasses Claude Fable~5.2 (64.9$^\dagger$, +7.2) and approaches human teleoperation (80.42 overall; 79.25 non-Open). $^\ast$Seed~3, 4-dim non-Open average (Open tasks pending). $^\dagger$Anthropic-reported RoboDojo Sim overall (max effort). Other baselines: RoboDojo leaderboard (2026-10-14).}
\label{fig:robodojo-overall}
\end{figure}

Figure~\ref{fig:robodojo-overall} compares our two RoboDojo tiers against published leaderboard policies, public robot agents, and frontier closed models (Claude Opus 5.5 and Claude Fable 5.2), while Table~\ref{tab:main} separates measured \fast{} results from the compiled skill-program \maxmode{} ceiling. \fast{} is compared with the Simate-beta policy it wraps (and GUI-Owl-1.5-32B on OSWorld); \maxmode{} uses no VLA and is evaluated across the 34 non-Open RoboDojo tasks in four dimensions (Table~\ref{tab:maxdims}).

\begin{table}[htbp]
\centering
\caption{\textbf{\fast{} measures low-cost gains; compiled skill-program \maxmode{} reaches 72.12 (64.58\% SR) across the 34 non-Open RoboDojo tasks.} Policy alone means Simate-beta for \fast{} and GUI-Owl-1.5-32B on OSWorld; \maxmode{} (seed~3, PR~\#266) uses no VLA and runs compiled Python skill programs with SAM~3 and 14D joint control, and is not an ablation control. Calls and cost are per episode; $^\dagger$ denotes a leaderboard result on maintainers' hardware, $^\ddagger$ denotes RoboProbe with DeepSeek-Flash at 10 episodes per task, and $^\S$ denotes 0 runtime LLM calls at evaluation with the \$0.18 local per-episode cost estimate retained.}
\label{tab:main}
\footnotesize
\setlength{\tabcolsep}{2pt}
\begin{tabular*}{\columnwidth}{@{\extracolsep{\fill}}llccOcc@{}}
\toprule
Benchmark / tier & Metric & \makecell{Policy\\alone} & \makecell{LM\\alone} & Harness & Calls & \makecell{Cost\\(\$)} \\
\midrule
RoboDojo, \fast{} (5-dim, 42 tasks) & Score & 33.95$^\dagger$ & 2.99$^\ddagger$ & 39.59 & 3.3 & 0.006 \\
RoboDojo, \maxmode{} (4-dim non-Open, 34 tasks) & Score & -- & -- & \textbf{72.12} & 0$^\S$ & 0.18$^\S$ \\
\midrule
OSWorld, \fast{} & Success & 46.40 & 34.04 & 59.36 & 18.7 & 0.006 \\
OSWorld 2.1, \fast{} & Score & 1.2 & 3.42 & 9.6 & 95.2 & 0.05 \\
\bottomrule
\end{tabular*}
\end{table}

\begin{table}[htbp]
\centering
\caption{\textbf{\maxmode{} (seed~3) lifts every non-Open RoboDojo dimension far above \fast{}, reaching 72.12 Score (64.58\% SR) across 34 tasks.} Progress is 100\% (34 non-Open tasks $\times$ 1 seed, seed~3; unweighted per-task mean 71.44 Score / 63.8\% SR). \fast{} and human teleoperation (Table~\ref{tab:leaderboard}) are shown for reference: \maxmode{} surpasses human teleoperation on Precision (72.22 / 69.25\% vs.\ 68.06 / 64.00\%) and closely matches it on Memory (74.55 / 74.00\% vs.\ 75.25 / 74.33\%). Full per-task and Standard-vs.-Random tables are in App.~\ref{app:pertask}.}
\label{tab:maxdims}
\footnotesize
\setlength{\tabcolsep}{4pt}
\begin{tabular*}{\columnwidth}{@{\extracolsep{\fill}}lcccc@{}}
\toprule
Dimension (\# tasks) & \makecell{\fast{}\\(Score / SR \%)} & \makecell{\maxmode{}\\(Score)} & \makecell{\maxmode{}\\(SR \%)} & \makecell{Human teleop.\\(Score / SR \%)} \\
\midrule
Generalization (12) & 36.69 / 29.05 & \textbf{67.57} & 62.33 & 90.05 / 87.83 \\
\quad\emph{Standard (25 ep./task)} & -- & \emph{75.25} & \emph{70.00} & -- \\
\quad\emph{Random (25 ep./task)} & -- & \emph{59.90} & \emph{54.67} & -- \\
Precision (8) & 37.02 / 29.75 & \textbf{72.22} & 69.25 & 68.06 / 64.00 \\
Long-Horizon (8) & 59.81 / 45.42 & \textbf{74.12} & 52.75 & 83.63 / 74.25 \\
Memory (6) & 47.89 / 47.56 & \textbf{74.55} & 74.00 & 75.25 / 74.33 \\
\midrule
\oursrow 4-Dim Avg (34 non-Open) & 45.35 / 37.95 & \textbf{72.12} & \textbf{64.58} & 79.25 / 75.10 \\
\bottomrule
\end{tabular*}
\end{table}

\thinparagraph{Robots, against their own policy.} Simate-beta is the leaderboard of 2026-10-14 (Table~\ref{tab:leaderboard}). Under the full protocol, \fast{} scores 39.59 (SR 33.54) against 33.95 (SR 27.96) for Simate-beta, at 3.3 model calls and \$0.006 per episode. By dimension the scores move from 35.09 to 36.69 on Generalization, 34.35 to 37.02 on Precision, 57.84 to 59.81 on Long-Horizon, 33.33 to 47.89 on Memory, and 9.12 to 16.54 on Open (Table~\ref{tab:paired}). Per task, the mean gain is 4.8 points, with 12 tasks higher, 30 equal, and none lower (Table~\ref{tab:pertask}). The largest gains are tasks the policy cannot read: \code{press\_by\_number} (0.67 to 88), \code{solve\_equation} (0 to 46), and \code{arrange\_largest\_number} (11.40 to 25.30). \code{general\_pickup} rises from 49.33 to 58. Separately, our compiled skill-program \maxmode{} evaluation (\code{HarnessTree (arx\_x5)}, seed~3 over all 34 non-Open tasks; Table~\ref{tab:maxdims}) reaches 72.12 Score (64.58\% SR; unweighted per-task mean 71.44 Score / 63.8\% SR) with zero VLA and zero runtime LLM calls, gaining +26.77 points over \fast{}'s 4-dimension mean (45.35). Gains are largest on Precision (37.02 to 72.22, surpassing human teleoperation's 68.06 / 64.00\% SR) and Generalization (36.69 to 67.57; 75.25 Standard vs.\ 59.90 Random, $\Delta = -15.35$ Score / $-15.33$ SR), while Long-Horizon reaches 74.12 (52.75\% SR) and Memory reaches 74.55 (74.00\% SR, closely matching human teleoperation's 75.25 / 74.33\%). Per-task and Standard-vs.-Random breakdowns are in App.~\ref{app:pertask}.

\finding{1}{Under the full RoboDojo protocol, \fast{} scores 39.59 against 33.95 for the Simate-beta policy it wraps, at 3.3 model calls and \$0.006 per episode (Table~\ref{tab:main}); the \fast{} per-task comparison has 12 tasks higher, 30 equal, and none lower (Table~\ref{tab:paired-pertask}). On \maxmode{}, the compiled skill-program deployment reaches 72.12 Score (64.58\% SR) across all 34 non-Open tasks with zero runtime LLM calls (+26.77 over \fast{}'s 45.35), surpassing human teleoperation on Precision (Tables~\ref{tab:main} and~\ref{tab:maxdims}).}

\thinparagraph{Computers.} On OSWorld, our harness succeeds on 59.4\% of 361 tasks against 46.4\% for GUI-Owl-1.5-32B alone, at 18.7 model calls per episode. It called the GUI model in 5 of 361 episodes: 99.5\% of its successes come from programs over the desktop skills alone.

\subsection{Full-game Minecraft completion and reflex behavior tree}
\label{sec:minecraft}

\begin{figure}[htbp]
\centering
\includegraphics[width=\linewidth]{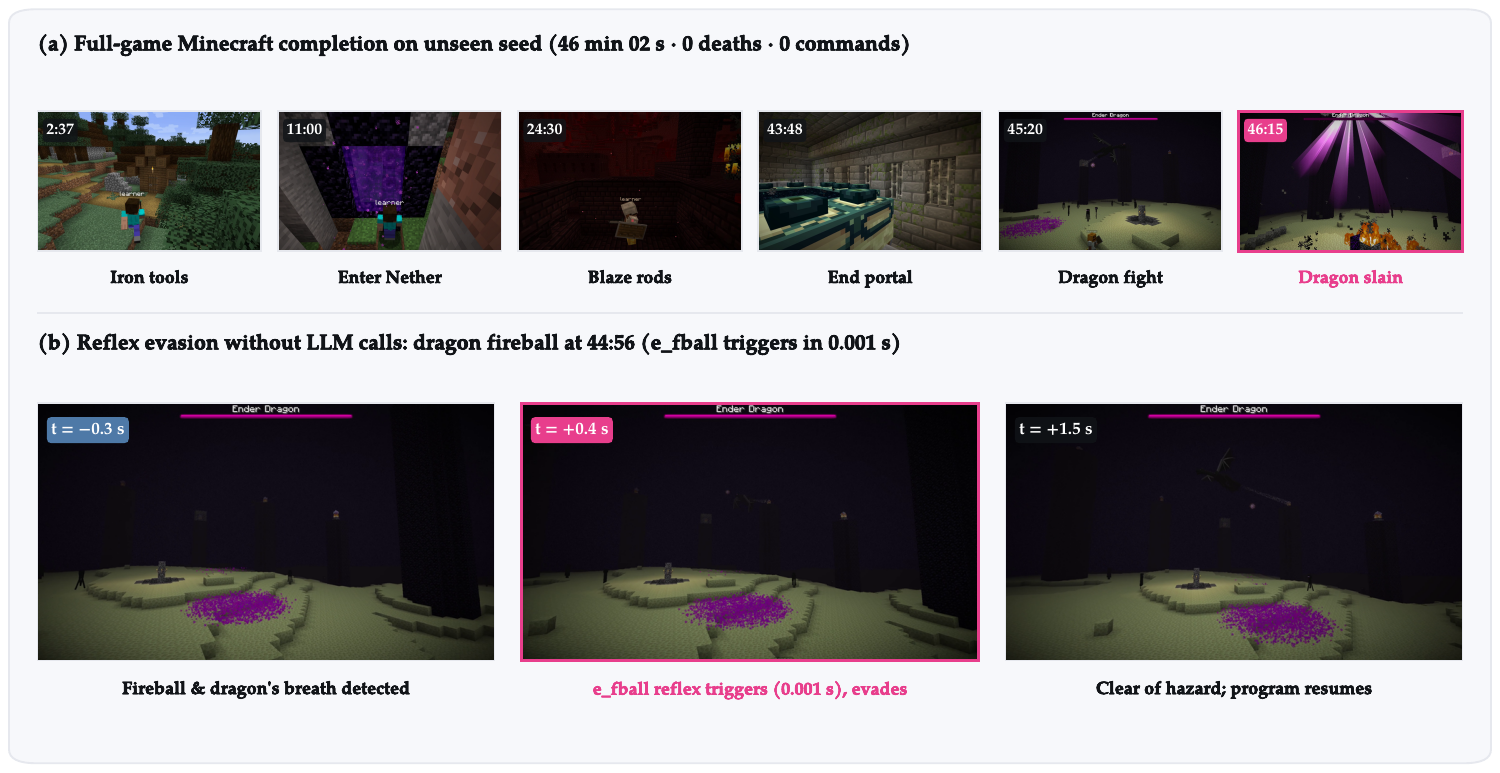}
\caption{\textbf{Full-game Minecraft completion (46\,min 02\,s, 0 deaths, 0 commands) and sub-millisecond reflex evasion.} \emph{(a)}~Third-person replay frames across the unseen-seed run from iron tools (2:37) through the Nether, End portal, and Ender Dragon kill (46:02, disintegration at 46:15). \emph{(b)}~At 44:56 during the dragon fight, the \code{e\_fball} reflex detects an incoming dragon fireball and dragon's breath and initiates evasion in 0.001\,s without querying the LLM, handing control back to the running program once clear.}
\label{fig:minecraft-f193}
\end{figure}

To test long-horizon autonomy and real-time reactive control under a live clock, we evaluate \ours{} on Minecraft Java Edition 1.16.1 (Easy) via a Mineflayer body~\citep{mineflayer,wang2023voyager} using Claude Fable 5.2 at medium reasoning effort, starting from an empty inventory on an unseen world seed (\code{4103040343007622242}) with zero game commands. Starting from a practiced library of 49 notes, 12 skills (growing to 13 during play), and a 20-node reflex behavior tree, \ours{} completes the entire game in a single attempt in \textbf{46\,min 02\,s} game time with \textbf{0 deaths} and \textbf{0 commands} (Figure~\ref{fig:minecraft-f193}, Table~\ref{tab:mc-f193}).

\begin{table}[htbp]
\centering
\caption{\textbf{Chronological milestones of the unseen-seed Minecraft completion run (\code{f193}).} One attempt on Java Edition 1.16.1 (Easy), seed \code{4103040343007622242}, with 0 deaths and 0 game commands. The 12-pearl timestamp is the first logged inventory showing $\ge$12 pearls (16 held), an upper bound.}
\label{tab:mc-f193}
\footnotesize
\setlength{\tabcolsep}{4pt}
\begin{tabular*}{\columnwidth}{@{\extracolsep{\fill}}lrl@{}}
\toprule
Milestone & Game time & Evidence source \\
\midrule
Wooden and stone tools & 1\,min 28\,s & Advancement \emph{Getting an Upgrade} \\
Iron tools & 2\,min 35\,s & Advancement \emph{Isn't It Iron Pick} \\
Enter the Nether & 11\,min 08\,s & Advancement \emph{We Need to Go Deeper} \\
12+ Ender pearls (bartering) & 17\,min 28\,s & First logged inventory ($\ge$12; 16 held) \\
7 Blaze rods & 24\,min 46\,s & First logged inventory (7 held) \\
Find the stronghold & 43\,min 27\,s & Advancement \emph{Eye Spy} \\
Open \& enter End portal & 43\,min 57\,s & Portal opened 43\,min 47\,s; \emph{The End?} \\
\midrule
\oursrow\textbf{Kill the Ender Dragon} & \textbf{46\,min 02\,s} & \textbf{0 deaths, 0 commands, 128 calls (\$14.40)} \\
\bottomrule
\end{tabular*}
\end{table}

\thinparagraph{Reflex behavior tree and real-time control.}
Across the 2{,}767.8\,s run, the model is called 128 times (118 between world join and dragon death; \$14.40 total cost) with a median reply latency of 2.25\,s (mean 3.58\,s, max 23.75\,s). Because model-written programs keep executing asynchronously while the model deliberates, programs are active for 94.0\% of game time (2{,}602.6\,s), the model is replying for 15.1\% (418.3\,s, overlapping), and the 20-node reflex behavior tree ticks at a median 47\,ms period (50\,ms target, 58{,}829 ticks). In \code{f193}, the tree is organized under four top-level branches (\code{eat}, \code{ow}, \code{nether}, \code{end}) and fires 33 times (2.3\% of game time, 64.6\,s): 18~\code{eat}, 7~\code{e\_fball} (dodging dragon fireballs), 4~\code{melee}, 3~\code{shot}, and 1~\code{end}. Condition-to-action latency is 0.001\,s in median (0.001\,s for \code{eat} and \code{e\_fball}, 0.477\,s for \code{melee}), orders of magnitude faster than a median model call (App.~\ref{app:minecraft}).

\begin{figure}[htbp]
\centering
\includegraphics[width=\linewidth]{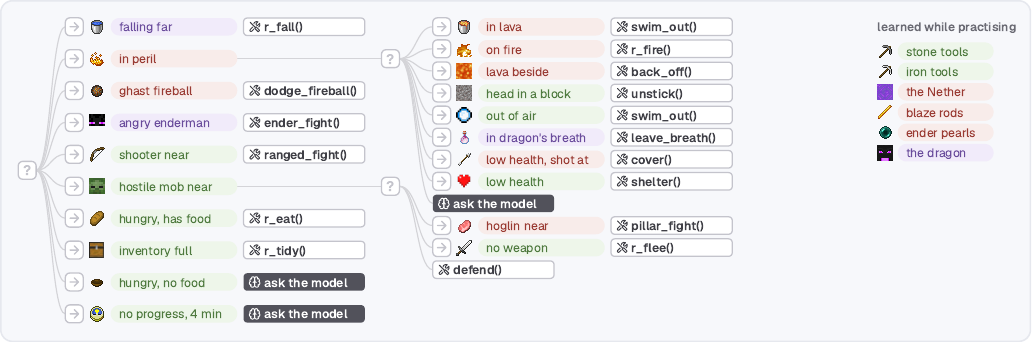}
\caption{\textbf{Reference reflex behavior tree grown across Minecraft practice stages.} Each node pairs a sensed condition with an immediate response in priority order (20 nodes across body hazards, external threats, needs, and model notifications); colours indicate the stage in which each node was learned, and black nodes escalate to the language model. Run \code{f193} uses a 20-node four-branch tree (\code{eat}, \code{ow}, \code{nether}, \code{end}) following the same priority-ordered execution model.}
\label{fig:mc-tree}
\end{figure}

Figure~\ref{fig:mc-tree} illustrates the priority-ordered behavior-tree structure grown across Minecraft practice stages (20 nodes spanning body hazards, external threats, needs, and model notifications; uncovered situations escalate to the model). To isolate the tree's contribution under repeatable threats, Table~\ref{tab:mc-hazards} reports controlled hazard trials (10 trials per hazard) comparing an empty tree, a hand-written tree, and a grown reflex tree: with the grown tree, the agent acts within 0.13--0.54\,s of a fall, hostile mobs, or dragon's breath and survives 39 of 50 trials (29 of 30 across those three hazards and 10 of 10 drownings), whereas an empty tree dies in all 50 trials before the model can reply (median 3.2\,s) and a hand-written tree survives 23 of 50.

\begin{table}[htbp]
\centering
\caption{\textbf{Controlled hazard trials: reflexes answer threats before the model can reply.} Survival and median time to the first action (Act, in seconds) over 10 trials per hazard with an empty tree, a hand-written tree, and a grown reflex tree (vs.\ 3.2\,s median model decision).}
\label{tab:mc-hazards}
\footnotesize
\setlength{\tabcolsep}{3pt}
\begin{tabular*}{\columnwidth}{@{\extracolsep{\fill}}lcccccc@{}}
\toprule
 & \multicolumn{2}{c}{Empty tree} & \multicolumn{2}{c}{Hand-written} & \multicolumn{2}{c}{Grown tree} \\
\cmidrule(lr){2-3}\cmidrule(lr){4-5}\cmidrule(lr){6-7}
Hazard & Surv. & Act (s) & Surv. & Act (s) & Surv. & Act (s) \\
\midrule
Lava & 0/10 & -- & 0/10 & 0.05 & 0/10 & 0.15 \\
Fall & 0/10 & -- & 10/10 & 0.52 & 10/10 & 0.54 \\
Drowning & 0/10 & -- & 7/10 & 1.31 & 10/10 & 8.78 \\
Hostile mobs & 0/10 & -- & 4/10 & 0.23 & 9/10 & 0.13 \\
Dragon's breath & 0/10 & -- & 2/10 & 0.76 & 10/10 & 0.19 \\
\midrule
\oursrow\textbf{Total} & \textbf{0/50} & -- & \textbf{23/50} & -- & \textbf{39/50} & -- \\
\bottomrule
\end{tabular*}
\end{table}
\FloatBarrier

\subsection{Which layer does the work (Q2)}
\label{sec:ladder}

\thinparagraph{Why ablations stay on \fast{}.}
\label{sec:fast-ablations}
The ablations answer what the harness contributes, not which combination of components scores highest. We anchor the ladder, one-component model/policy swaps, and frozen-library experiments to \fast{} so that each declared change can be isolated while the remaining models, skills, runtime, layouts, and budget are controlled within that comparison; the existing full-protocol versus subset distinctions remain explicit. Its low inference cost makes paired checks practical, and its default configuration gives a reproducible reference. \maxmode{} replaces runtime LLM orchestration and VLA handover with compiled Python skill programs over SAM~3 and joint control. It answers only ``how high is the compiled skill-program ceiling?'' A difference between tiers is therefore not a causal estimate of any layer or skill. No \maxmode{} protocol ablation is claimed; all existing paired and per-task numbers below and in the appendix remain \fast{} results (with \maxmode{} per-task tables clearly separated in App.~\ref{app:pertask}).

\thinparagraph{Interface ladder.}
This ladder is an ablation of \fast{}, with R4 denoting the full \fast{} configuration; it does not include \maxmode{}.
To separate the layers from the model, we compare a ladder of interfaces with the same language model, runtime, shield, and budget (Table~\ref{tab:ladder}): the learned policy alone (L1); the language model choosing actions directly (R0); one action per call from a fixed vocabulary of skills that includes the learned policy (R1, robots only); programs over analytic skills without learned skills (R2); and the full system (R4). A rung with programs and learned skills but no reactive layer (R3) is the full system on RoboDojo, where the default agent wrote no guards; in 136 RoboDojo episodes of the full system, handlers resolved no events and the verifier was called 0.1 times per episode.

\thinparagraph{Where the gain comes from.}
On robots the learned policy carries most of the subset: alone it scores 41.6, and programs without it (R2) score 10.7 at 20.3 calls per episode, with 0 on making toast, pouring, and packing, which the full system hands to the policy. A fixed vocabulary that includes the policy (R1) scores 28.2 on layouts 0--7, below the policy alone, since every action costs a model call; writing programs over the same skills (R4) reaches 46.0. The gain is concentrated on \code{arrange\_largest\_number} (11.40 to 25.30), \code{pour\_balls\_into\_vase} (45.33 to 58), and \code{general\_pickup} (49.33 to 58). On computers programs carry the work: without the GUI model (R2) the agent succeeds on 56.6\%, with it (R4) on 59.4\%, and the GUI model alone on 46.4\%. The R2–R4 difference (43 tasks better, 33 worse) is within the spread of a repeated run (the GUI model alone solved 10, 11 and 13 of the same 20 development tasks in three runs).

\begin{table}[htbp]
\centering
\caption{\textbf{Learned skills do most of the robot work in \fast{}; programs extend their reach.} This \fast{} interface ablation uses eight comparison tasks (L1: official Simate-beta; R4: \fast{} seed 0, both full-protocol task means; R1/R2: layouts 0--7) and the OSWorld benchmarks; -- means not run, $^\dagger$ is RoboProbe's full-protocol DeepSeek-Flash result for reference, and calls and cost are in App.~\ref{app:robot}.}
\label{tab:ladder}
\footnotesize
\setlength{\tabcolsep}{3pt}
\begin{tabular*}{\columnwidth}{@{\extracolsep{\fill}}lcccc@{}}
\toprule
Configuration & Learned & RoboDojo & OSWorld & OSWorld 2.1 \\
\midrule
L1 Policy alone & \cmark & 41.6 & 46.4 & 1.2 \\
R0 LM acting directly & \xmark & 2.99$^\dagger$ & 34.0 & 3.4 \\
R1 Fixed skills & \cmark & 28.2 & -- & -- \\
R2 Programs, no learned skills & \xmark & 10.7 & 56.6 & 12.3 \\
\oursrow R4 \ours{} (\fast{}) & \cmark & 46.0 & 59.4 & 11.7 \\
\bottomrule
\end{tabular*}
\end{table}

\finding{2}{Learned skills carry most of the robot comparison subset: programs without them score 10.7 at 20.3 calls per episode (Table~\ref{tab:ladder}, App.~\ref{app:robot}). The default RoboDojo agent wrote no guards, so its reported gain does not establish a contribution from model-written reactive control.}

\subsection{Any language model, any learned policy (Q3)}
\label{sec:anymodel}

\thinparagraph{One-component swaps.}
These are one-component ablations anchored to \fast{}; the compiled skill-program \maxmode{} deployment is not one of these swaps.
We change one part at a time (Table~\ref{tab:anymodel}). With the learned policy fixed, we swap the language model; with DeepSeek V4.1 Flash fixed, we swap the learned policy, a second VLA on robots and a second GUI action model on computers. Each swap edits only a model file or a service manifest; the capability description of each new policy is generated from its own runs on development layouts or tasks.

\thinparagraph{Model and policy outcomes.}
Every language model runs the harness unchanged. On the eight tasks, Simate-beta scores 41.6 and DeepSeek V4.1 Flash with the harness scores 46.0 (SR 30.7 and 33.8). Grok 4.7 scores 43.0 and Qwen3.5 28.9 on layouts 0--7 of the same tasks, at 10 and 7 times the cost per episode of DeepSeek on the full protocol. Swapping Simate-beta for G0.5 on those layouts changes the score from a gain of 4.4 over 41.6 to +7.3 over 25.0 alone, with the harness at 32.3. On OSWorld's 361 tasks, GUI-Owl-1.5-32B alone succeeds on 46.4\% and DeepSeek V4.1 Flash with the harness on 59.4\%, at 18.7 calls per episode. Swapping it for UI-TARS-1.5-7B~\citep{qin2025uitars} changes the score from a gain of 13.0 over 46.4 to +27.9 over 28.6 alone, with the harness at 56.5 and 19.3 calls per episode. The agent called the GUI model in 5 and 3 of the 361 episodes, and without one (R2) the harness scores 56.6, so on computers the gain over the policy comes from the programs rather than from the policy: the three configurations in which the language model does the work differ by run-to-run spread.

\begin{table}[htbp]
\centering
\caption{\textbf{One-component swaps from \fast{} leave the harness unchanged, but outcomes vary.} These are \fast{}-anchored ablations, not \maxmode{} results. The eight robot comparison tasks and the OSWorld subset report Score/SR in \% and per-episode calls and cost; policy-alone and DeepSeek rows are full-protocol task means, while other rows use layouts 0--7. }
\label{tab:anymodel}
\footnotesize
\setlength{\tabcolsep}{3pt}
\begin{tabular*}{\columnwidth}{@{\extracolsep{\fill}}lcrr@{}}
\toprule
\multicolumn{4}{@{}l}{\emph{(a) Language model; learned policy Simate-beta}} \\
Language model & Score / SR & Calls & Cost (\$) \\
\midrule
None (policy alone) & 41.6 / 30.7 & 0 & 0 \\
DeepSeek V4.1 Flash & 46.0 / 33.8 & 3.3 & 0.006 \\
Grok 4.7 (low effort) & 43.0 / 34.4 & 4.4 & 0.110 \\
Qwen3.5-397B-A17B (open weights) & 28.9 / 17.5 & 6.5 & 0.077 \\
\bottomrule
\end{tabular*}

\vspace{4pt}
\begin{tabular*}{\columnwidth}{@{\extracolsep{\fill}}llcOc@{}}
\toprule
\multicolumn{5}{@{}l}{\emph{(b) Learned policy; language model DeepSeek V4.1 Flash}} \\
Policy & Type & Alone & + \fast{} & $\Delta$ \\
\midrule
Simate-beta & VLA & 41.6 & 46.0 & +4.4 \\
GalaxeaVLA G0.5 & VLA & 25.0 & 32.3 & +7.3 \\
\midrule
GUI-Owl-1.5-32B & GUI & 46.4 & 59.4 & +13.0 \\
UI-TARS-1.5-7B & GUI & 28.6 & 56.5 & +27.9 \\
\bottomrule
\end{tabular*}
\end{table}

\subsection{Learning from past episodes (Q4)}
\label{sec:rsi}

All weak-start and frozen-library comparisons in this subsection are ablations of \fast{}, with its models, policies, and budget; none is a \maxmode{} result.

\thinparagraph{A weak starting point.}
The full agent's advantage is experience written into the harness: which tasks to hand to the learned policy, and rules the policy cannot read. The gain from 0.67 to 88 on \code{press\_by\_number} is one such rule. Stripping that experience and keeping the same models, skills, and services leaves a weak harness (App.~\ref{app:rsi}). On layouts 0--3 of pack~0 it scores 0 on \code{make\_toast}, because it never hands the task to the policy, 0 on \code{press\_by\_number}, and 50 on \code{general\_pickup}, against 87.5, 100, and 75 for the full agent on those same layouts.

\thinparagraph{Frozen-library comparison.}
A library can only add what this experience still leaves unused. Grown from the full agent on three robot tasks (two notes kept), it changes nothing on unseen layouts: 37.4 without and 37.6 with it on 35 paired layouts of pack~1, better on 5 and worse on 7. We therefore grow it from the weak harness, over three rounds on pack~0: four exploration layouts per round, and at most two candidates, each kept if it adds two successes on six paired validation layouts. We then evaluate the weak harness with and without the frozen library, and the full agent, on 20 layouts of pack~1 (Table~\ref{tab:rsi}), and report the share of the gap that the library recovers. This experiment is separate from our leaderboard entry, which uses no library.

\thinparagraph{What the library recovers.}
The library raises the weak harness from 25.4 to 40.8 and recovers 31\% of its gap to the full agent, with one note. The note, written after a \code{make\_toast} episode in which the agent spent its budget probing for the toaster's slot, says that \code{run\_policy} hands over the whole episode and should be called early for insertions into receptacles that the perception skills cannot localize; it is the routing rule of our hand-written strategy step, found again from one failure. On \code{make\_toast} it recovers 88\% of the gap (16.2 to 52.5, against 57.5 for the full agent) and cuts model calls from 24.1 to 13.4 per episode; on \code{general\_pickup}, where no entry came from the task itself, the same note lifts the score from 60.0 to the full agent's 70.0.

\thinparagraph{What the traces do not teach.}
On \code{press\_by\_number} it recovers nothing. The full agent's 100 on these layouts, and its 88 under the full protocol, come from a rule we wrote down from our own earlier runs, that the confirm button follows each card's presses rather than only the last, and no failed trace shows it, so six candidates over three rounds added no success. A library learns what an episode reveals; the harness already contains what we wrote down.

\begin{table}[htbp]
\centering
\caption{\textbf{The frozen library helps a weak \fast{} harness, not the already tuned \fast{} agent.} This \fast{} ablation compares the weak harness, its library, and the full agent on the same 20 unseen layouts of pack~1, with Recovered denoting the share of the gap closed; these are not Table~\ref{tab:pertask}'s full-protocol scores, and the last row starts from full \fast{} on its three tasks.}
\label{tab:rsi}
\footnotesize
\setlength{\tabcolsep}{3pt}
\begin{tabular*}{\columnwidth}{@{\extracolsep{\fill}}lcccc@{}}
\toprule
Task & Weak & + Library & Full \fast{} & Recovered \\
\midrule
\code{make\_toast} & 16.2 & 52.5 & 57.5 & 88\% \\
\code{press\_by\_number} & 0.0 & 0.0 & 100.0 & 0\% \\
\code{general\_pickup} & 60.0 & 70.0 & 70.0 & 100\% \\
\midrule
Mean & 25.4 & 40.8 & 75.8 & 31\% \\
\midrule
\multicolumn{5}{@{}l}{Entries kept: notes 1, memory 0, skills 0, reactive 0} \\
\multicolumn{5}{@{}l}{From the full agent: 37.4 without, 37.6 with its library (35 paired layouts)} \\
\bottomrule
\end{tabular*}
\end{table}

\finding{3}{A frozen library raises the weak harness from 25.4 to 40.8 on 20 unseen layouts of pack~1, recovering 31\% of its gap to the full agent. Starting from the full agent instead gives 37.4 without the library and 37.6 with it on 35 paired layouts (Table~\ref{tab:rsi}); the leaderboard entry uses no library.}

\subsection{Reactivity, safety, and extension}
\label{sec:reactive}
\label{sec:safety}
\label{sec:extend}

\thinparagraph{Reacting without the model.} A guard evaluates in 0.006\,ms and an intercept controller in 1.8\,ms per camera frame, against a 40\,ms control period and a median of 34.2\,s for one model decision of the agent. In scripted descents of the open jaws onto the objects of \code{general\_pickup}, with no model in the loop, a guard that stops the arm once it stops going down ended the motion within two ticks of contact on all 9 layouts; without it the same motion went on until the skill reported a blocked arm, 14 ticks (0.56\,s) later in median, ending 0.07--0.24\,rad from its command, on all 10 layouts (App.~\ref{app:reactive}).

\thinparagraph{Safety.} Property-based tests generated 50{,}049 commands; the shield forwarded no invalid command and changed no valid one, and all four fault-injection scenarios stopped the robot. A shield that also enforced velocity and acceleration bounds reduced a learned policy running alone from 46.4 to 17.1 on seven development tasks, which is why the shield only rejects; with it the same policy scores 47.2. Across our desktop runs the shield blocked 61 of 13{,}939 input steps on OSWorld and 202 of 23{,}100 on OSWorld 2.1; rejections per 1{,}000 robot simulation commands were not aggregated (App.~\ref{app:tests}).

\thinparagraph{Extending the platform.} A language model takes one model file, a learned policy or perception model one service manifest, an embodiment one profile, and a benchmark one worker adapter, with no change to the harness (App.~\ref{app:extend}). Adding computers as a second kind of embodiment took 14 files and 1{,}187 lines, 0 of them in the shared harness.

%% file: sections/05_limitations.tex
\section{Limitations}
\label{sec:limitations}

\thinparagraph{Decision latency.}
High-level decisions take seconds and account for most of the cost. Handlers and the reactive layer reduce how often they are needed, not their latency: frequent replanning remains slow.

\thinparagraph{Learned skill and training data.}
The low level is only as skilled as the learned policies it can call; when no suitable policy exists, precision falls back to analytic skills. Our RoboDojo policies are trained on RoboDojo demonstrations, which matters when comparing with training-free methods.

\thinparagraph{Reactive code.}
Model-written code runs without model oversight. Its time budget, restrictions, and the shield bound its effect, but a poor controller can still waste an episode.

\thinparagraph{Safety boundary.}
The robot shield cannot certify contact forces without force sensing. The computer shield relies on the virtual machine for everything it does not reject.

\thinparagraph{Evaluation scope.}
We evaluate tabletop manipulation and one desktop operating system in virtual machines.

\thinparagraph{Deployment ceiling versus controlled evidence.}
Measured robot results and all existing ablations belong to \fast{}. The compiled skill-program \maxmode{} ceiling (72.12 Score / 64.58\% SR across 34 non-Open tasks on seed~3, XPolicyLab PR~\#266) is separate from that controlled comparison: it represents a compiled-program design ceiling with structural Agent Track residuals (instruction-selected complete task programs, private early-stop, and calibration priors) and is not a claim of verified Agent Track compliance. The 8 Open tasks and multi-seed averages for \maxmode{} remain to be completed. The ceiling alone cannot establish which component contributes the gain.

%% file: sections/06_conclusion.tex
\section{Conclusion}
\label{sec:conclusion}

Trained action models and frontier models acting directly fail in complementary ways, on robots and on computers, because each occupies only part of the control hierarchy that acting needs. \ours{} restores the full hierarchy and lets a coding agent program it: the agent plans at the high level, composes bounded skills including learned policies at the low level, and writes the guards and controllers that react at every step, all above a fixed shield. Because every model, robot, and computer enters through configuration, the same harness runs any language model and any learned policy, on simulated robots and desktops. Its measured, low-cost \fast{} deployment scores 39.59 on RoboDojo (against 33.95 for Simate-beta alone) and 59.4\% on OSWorld (against 46.4\% for GUI-Owl-1.5-32B alone), and anchors the ablations. The compiled skill-program \maxmode{} configuration reaches 72.12 Score (64.58\% SR) across the 34 non-Open RoboDojo tasks with zero runtime LLM calls (against 45.35 for \fast{} across the same four dimensions), as a compiled-program ceiling rather than a replacement for controlled \fast{} evidence. We release the platform and its evaluation tooling to support further work on agents that act.

%% file: sections/appendix_details.tex

\section{Evaluation Protocol}
\label{app:protocol}

This is the protocol of the measured \fast{} results and their declared ablations. The separately reported \maxmode{} presentation ceiling is not a completed multi-seed evaluation under this protocol; its robot deployment settings are documented in App.~\ref{app:subset}.

\textbf{Frozen configuration.} A configuration consists of the model of every role with its reasoning effort, the call budget, the prompts, the enabled skills, the learned policies and their capability descriptions, the library, and the embodiment profile. It is fixed before any evaluation layout is run and recorded by content hash with every result.

\textbf{Inputs.} The policy receives what the benchmark's official client hands a policy: the instruction, the camera images, the measured joint positions, the end-effector poses, and the last gripper commands, with camera calibration from the embodiment profile. It does not receive depth (disabled in RoboDojo's evaluation configuration), task names, step limits, task files, success checkers, object annotations, evaluation seeds, or simulator state. The ``with task description'' setting of RoboProbe~\citep{zhang2026roboprobe} is not used in our results. After \code{finish()}, both arms return to the start pose when the profile asks for it, which RoboDojo requires for most tasks to count.

\textbf{Time.} An episode may run for 5400\,s. A program cell is stopped at 1800\,s, except a cell that hands the task to the learned policy: that cell uses the time the episode has left, so a policy that is still moving is not cut off and scored as a failure.

\textbf{Isolation and resets.} Each episode's Python kernel runs in its own user, mount, and process namespaces with a fresh workspace; it can reach only the model endpoints and the policy and perception servers. The workspace and episode memory are deleted after every episode. A single model call must return within the benchmark's 120-second action timeout.

\textbf{Layouts.} System development, prompt design, and the capability descriptions of learned policies use procedurally generated development layouts. The comparisons of Q2 and Q3 run every configuration on the same official layouts 0--7 of pack~0. A library grows on official layouts of pack~0 and is evaluated on layouts of pack~1. An official layout that does not settle after reset is replaced by the pack's next unused layout, as RoboDojo's own evaluation loop does.

\textbf{Computer benchmarks.} On OSWorld the agent receives the instruction and the screenshot, without the accessibility tree; each episode reverts the virtual machine to its snapshot and runs the task's own setup, and the task's evaluator runs inside the worker after the episode. Details are in App.~\ref{app:computer}.

\section{Comparison Subset and Configurations}
\label{app:subset}

\thinparagraph{Deployment reference.} Table~\ref{tab:deployments} records the two robot deployment tiers of \ours{}. \fast{} is the default and the reference for all reported robot ablations. \maxmode{} is the compiled skill-program adapter \code{HarnessTree (arx\_x5)} (XPolicyLab PR~\#266), which packages frozen Python skill programs over SAM~3 perception and 14D ARX-X5 joint control with no VLA checkpoint and zero runtime LLM calls.

\begin{table}[htbp]
\centering
\caption{\textbf{Robot deployment settings.} The two deployments share the XPolicyLab observation and joint-action contract, with \fast{} orchestrating a wrapped VLA via a low-cost LLM and \maxmode{} running compiled Python skill programs with SAM~3 perception and zero runtime LLM calls.}
\label{tab:deployments}
\footnotesize
\setlength{\tabcolsep}{4pt}
\begin{tabularx}{\linewidth}{@{}L{0.16\linewidth}YY@{}}
\toprule
Setting & \fast{} & \maxmode{} \\
\midrule
Packaging & \code{configs/default.toml} & \code{policy/HarnessTree} (eval-only XPolicyLab adapter, PR~\#266) \\
Program model & DeepSeek V4.1 Flash, medium reasoning effort & None at evaluation time (0 runtime LLM calls) \\
Learned policy & Simate-beta (\code{simate}); 14D joint actions & None (no VLA checkpoint) \\
Perception \& skills & Analytic and learned skills, reactive layer, handlers, verifier, and SAM~3 segmentation & Compiled Python skill programs + external SAM~3 HTTP service (\code{/segment}, \code{/segment\_point}) \\
Action interface & 14D joint actions (\code{action\_type=joint}); episode-level handover for A/C, program control for B & 14D joint actions via \code{HarnessRobot} (\code{action\_type=joint}, \code{eval\_batch=false}) \\
Budget & 30 model calls per episode; no further model calls after handover & 0 runtime LLM calls per episode \\
Evidence & 39.59 (5-dim, 42 tasks) under the reported \fast{} protocol; ablation reference & 72.12 Score / 64.58\% SR across 34 non-Open tasks (4 dims, seed~3); compiled skill-program ceiling \\
\bottomrule
\end{tabularx}
\end{table}

\thinparagraph{Observation and action contract.} Both deployments use \code{runtime.contract = "xpolicylab"} on the dual-arm ARX-X5 embodiment (\code{env\_cfg\_type=arx\_x5}, \code{action\_type=joint}). The policy receives the original instruction and three RGB streams (head and both wrists) at 25\,Hz, a 14-dimensional measured joint-state vector (six arm joints and one gripper joint per side), both \code{link6} poses, and the last gripper commands. Camera calibration comes from the embodiment. The contract exposes no depth, task name, or step limit.

\thinparagraph{Episode handover in \fast{}.} The first motion requires an explicit \code{start} choice. A or C starts Simate-beta from the untouched start pose with both arms and the original instruction. Handover can use the remaining episode time (up to 5400\,s), rather than the ordinary 1800\,s cell limit. With \code{post\_policy\_calls = 0} and \code{policy\_progress\_seconds = 0.0}, there is neither a later model decision nor periodic progress intervention. The initial run has a 5\,s stall stop once the arms have moved; waiting at the start does not count as a stall. If the initial run returns before episode termination, the driver continues the policy without the stall stop, not with a new model call. B keeps control with the program and its tools under the 30-call episode cap.

\thinparagraph{Compiled skill-program \maxmode{} (\code{HarnessTree (arx\_x5)}, XPolicyLab PR~\#266).} \code{HarnessTree (arx\_x5)} packages the harness's compiled Python skill programs as a standalone eval-only XPolicyLab agent adapter (\code{env\_cfg\_type=arx\_x5}, \code{action\_type=joint}, \code{eval\_batch=false}). It uses plain RGB observations, robot proprioception, and an external SAM~3 HTTP segmentation service (\code{/segment} and \code{/segment\_point}), with \emph{no VLA checkpoint and zero runtime LLM calls per episode}: the evaluator's Detail Description selects a frozen skill program that executes closed-loop joint control via \code{HarnessRobot}. As disclosed in PR~\#266, this configuration marks the compiled skill-program design ceiling with structural Agent Track residuals (instruction-to-program selection, private early-stop, and calibration priors) and is not presented as a verified Agent Track entry. An opt-in no-meta RSI geometry overlay derives scene geometry solely from live RGB, SAM~3 masks, and proprioception without stock asset literals (achieving 1.0 seed-0 SR on \code{push\_T} and \code{swap\_T} in single-episode verification).

\begingroup
\setlength{\emergencystretch}{2em}
The robot comparison subset contains \code{arrange\_\allowbreak largest\_\allowbreak number}, \code{pour\_liquid\_into\_cup}, \code{make\_toast}, and \code{pack\_objects\_into\_box} (Generalization), \code{pour\_balls\_into\_vase} (Precision), \code{organize\_table} (Long-Horizon), \code{swap\_blocks} (Memory), and \code{general\_pickup} (Open), each with official layouts 0--7 of pack~0. In the full evaluation of the submitted agent each scored between 14.0 and 71.8; the agent does \code{general\_pickup} and \code{arrange\_largest\_number} with its own tools and hands the others to the learned policy. The policy-alone and full-system scores in Tables~\ref{tab:ladder} and~\ref{tab:anymodel} are the unweighted means of these eight tasks. A first subset of tasks with two development layouts each did not separate the configurations: four of its tasks scored 0 or near 100 for every configuration and two changed outcome when a layout was run again. Table~\ref{tab:configs} lists the configurations of Sec.~\ref{sec:experiments}; each is a file that includes the default and changes the listed keys.
\par\endgroup

\begin{table}[htbp]
\centering
\caption{\textbf{Each ablation changes a declared part of \fast{}, the default agent.} Rows identify the configuration file or keys used for model, policy, interface, library, and embodiment comparisons; they are not \maxmode{} ablations.}
\label{tab:configs}
\footnotesize
\setlength{\tabcolsep}{3pt}
\begin{tabularx}{\linewidth}{@{}L{0.25\linewidth}X@{}}
\toprule
Configuration & What it changes \\
\midrule
\oursrow\ours{} \fast{} (R4) & \code{configs/default.toml}: all layers, DeepSeek V4.1 Flash for every role, Simate-beta, 30 calls per episode \\
Language model swap & \code{configs/models/<name>.toml}: the model of each role \\
Policy swap & \code{services/<name>.toml} and the \code{policies} list \\
R1 Fixed skills & direct mode, one action per call from locate, pick, place, and the learned policy; no reactive layer or handlers \\
R2 Programs & programs with handlers; no learned skills, no reactive layer \\
Reactive layer off & \code{layers.reactive = false} \\
Library & \code{[runtime.library]} path and layers \\
Weak start (Q4) & \code{configs/ablations/weak-init.toml}: the interface-only prompt pack, a neutral capability description of the learned policy, no strategy step \\
Computer (R4) & the desktop embodiment, its skills and prompts, DeepSeek V4.1 Flash, the GUI action model \code{services/}\allowbreak\code{gui-owl-1.5-32b.toml} (swap: \code{ui-tars-1.5-7b.toml}) \\
Computer (R2) & as above without learned skills \\
Computer (L1) & a fixed program that hands the instruction to \code{run\_policy} and calls no language model; after a step the shield rejects, the GUI model starts again from the current screen \\
Computer (R0) & the benchmark's own PromptAgent with DeepSeek V4.1 Flash at medium effort, one action per call, at most 30 calls on OSWorld and 100 on OSWorld 2.1 \\
\bottomrule
\end{tabularx}
\end{table}

\section{Low-Level Skill API}
\label{app:api}

The names below are the ones a robot program calls. Perception, geometry, and joint motion are the analytic skills. The tools by object id are what the default agent uses for contact.

\begin{lstlisting}[language=hpPython]
# Perception. point_to asks the same language model; a pointer service is optional.
get_observation() -> Observation
segment_text(observation, prompt) -> list[Mask]      # SAM 3
point_to(observation, prompt) -> list[tuple]         # pixels
locate(name) -> dict                                 # ids, footprints, reach
query_vlm(images, question) -> str

# Tools by object id. One contact, then the program ends and the scene is measured again.
pick(arm, object, grasp="auto", lift=None) -> dict
release(arm, into=None, onto=None, x=None, y=None) -> dict
transfer(arm, object, into=None, onto=None) -> dict
push(arm, object, x, y) -> dict
move_tip(arm, x, y, z) -> dict                       # free motion only; it does not touch
press(target, times=1, arm=None) -> dict
home(arms) -> Trace

# Joint motion, when a program does not use the tools above
move_eef(arm, pose, max_seconds=None, region=None, until=None) -> Trace
plan_grasp(observation, mask, top_down=False) -> dict | None

# Learned skills. start is the first motion.
list_policies() -> list
start(strategy, kind) -> Trace | None                # "A", "B", or "C", once
run_policy(name, instruction=None, max_seconds=None,
           stall_seconds=5.0) -> Trace               # a fresh run only from the start pose

# Handlers and memory
on(event, handler) -> None
recall(query, k=5) -> list                           # read-only during evaluation
finish(summary="")                                   # then the arms return to the start pose
\end{lstlisting}

\section{Reactive-Layer API}
\label{app:reactive}

\begin{lstlisting}[language=hpPython]
when(predicate, action, name=None) -> Guard     # action: "stop", "hold", "open_gripper", or an event name
watch(signal, low=None, high=None, event=None) -> Guard
run_controller(fn, hz, until=None, max_seconds=None, region=None, cameras=None) -> Trace
clear_guards(names=None) -> None
\end{lstlisting}

Guards and controllers must be pure functions of the observation and their own state, may not query models, access files, or use the network, and must finish within 20\,ms per tick. A violation stops the robot and raises \code{REACTIVE\_FAULT}.

Table~\ref{tab:reactive} lists the measurements summarized in Sec.~\ref{sec:reactive}.

\begin{table}[htbp]
\centering
\caption{\textbf{Scripted guards stop contact motions without waiting for a model call.} Panel (a) compares scripted latencies with the median over 398 model calls on the comparison subset; panel (b) descends open jaws from 10\,cm above a \code{general\_pickup} object to 3\,cm below the table on official pack~0 layouts 0--19 (omitting layouts with no object below an arm), stopping after two stationary ticks with a \code{when} guard or on a blocked arm without it.}
\label{tab:reactive}
\footnotesize
\setlength{\tabcolsep}{3pt}
\begin{tabular*}{\columnwidth}{@{\extracolsep{\fill}}lr@{}}
\toprule
\multicolumn{2}{@{}l}{\emph{(a) Latency}} \\
Guard: stop on the tick its observation satisfies it (ticks later) & 0 \\
Guard evaluation (ms) & 0.006 \\
Intercept controller, per camera frame (ms) & 1.8 \\
Control period (ms) & 40 \\
One model decision, median (s) & 34.2 \\
\bottomrule
\end{tabular*}

\vspace{4pt}
\begin{tabular*}{\columnwidth}{@{\extracolsep{\fill}}lcc@{}}
\toprule
\multicolumn{3}{@{}l}{\emph{(b) Stopping at contact}} \\
 & With guard & Without \\
\midrule
Layouts & 9 & 10 \\
Ended by & guard (9) & blocked arm (10) \\
Ticks of the descent (median) & 21 & 35.5 \\
Joint error at the end (rad) & -- & 0.07--0.24 \\
Object moved more than 3\,cm & 3 & 4 \\
\bottomrule
\end{tabular*}
\end{table}

\section{Embodiment Profile}
\label{app:embodiment}

The profile of RoboDojo's ARX X5 (abridged; camera calibration omitted). \code{embodiments/piper} is the same schema for the AgileX PiPER and is not calibrated; export refuses it until the rig is measured.

\begin{lstlisting}[language=hpToml]
name = "arx_x5"
robot = "ARX X5, two arms with parallel grippers (RoboDojo, X5A.urdf)"
control_hz = 25.0
cameras = ["cam_head", "cam_left_wrist", "cam_right_wrist"]
tip_offset_m = 0.150            # gripping-face centre from link6
gripper_empty_opening = 0.185   # normalized opening of an empty closed gripper
table_z = 0.765
return_to_start = true
planner_limits = { joint_velocity = 3.14, joint_acceleration = 10.0 }

[groups.left_arm]
joints = [0, 1, 2, 3, 4, 5]
gripper = 6

[groups.right_arm]
joints = [7, 8, 9, 10, 11, 12]
gripper = 13

[shield]                        # commands that are bugs
max_joint_jump_rad = 0.3
max_cartesian_jump_m = 0.25
workspace = { x = [-1.1, 1.1], y = [-1.25, 0.35], z = [0.70, 1.565] }

[xpolicylab]
env_cfg_type = "arx_x5"
action_type = "joint"
action_dim = 14
\end{lstlisting}

\section{Model Files and Service Manifests}
\label{app:manifests}

A model file binds roles to models; a service manifest makes a policy served by XPolicyLab a learned skill. Both are complete as shown, except for the abridged capability description.

\begin{lstlisting}[language=hpToml]
# configs/models/deepseek-flash.toml
include = ["grok-medium.toml"]
[main]
backend = "openai_chat"
base_url = "https://api.deepseek.com"
model = "deepseek-flash"            # DeepSeek V4.1 Flash
api_key_env = "DEEPSEEK_API_KEY"
extra_body = { thinking = { type = "enabled" }, reasoning_effort = "medium" }
\end{lstlisting}

\begin{lstlisting}[language=hpToml]
# services/simate.toml (abridged)
kind = "policy"
protocol = "xpolicylab"
vram_gb = 14.0
[client]
scoped = true                   # the policy's memory is scoped to the episode
description = """A visuomotor policy with a memory of past camera frames,
trained on whole RoboDojo tasks ... It cannot pick one object out of several
by reading what identifies it ... Usually finishes by itself: pouring a liquid
...; Often does part and leaves the rest: ...; Seldom finishes: ..."""
[xpolicylab]
policy = "Simate_beta"
action_type = "joint"
[[weights]]
modelscope_dataset = "RoboDojo-Benchmark/RoboDojo"
root = "ckpt/RoboDojo/Simate-beta/RoboDojo-sim-arx_x5-joint-0"
\end{lstlisting}

\section{Prompts}
\label{app:prompts}

The robot system prompt is \code{prompts/robodojo}. The excerpt is the part that decides who does the task.

\textbf{System prompt for R4 (\fast{}).}
\begin{lstlisting}
You control a dual-arm ARX X5 by writing Python. Each reply is one block:
  <python> ... </python>     a short program; one contact, then look
  <verify> ... </verify>     ask whether a claim about the scene holds
  <finish> ... </finish>     end the episode

Your first motion is start(strategy, kind), from the policy's description.
Own tools (B) only for a read it cannot do: a counted press, a missing number
or operator, the largest number, a 10 cm lift of one named object, or sorting
into the three baskets. The runtime enforces this on the instruction text.
Everything else is handed over (A or C) from the start pose. After that handover
the policy runs to the end of the episode, and later motions are refused.
Do not watch the scene before a handover.
\end{lstlisting}

\textbf{Prompt for R1.} At each step the model receives the instruction, the end-effector state of both arms, the result of the previous action, the shield decision, the remaining call budget, and the two most recent sets of camera images, and returns one action from a fixed vocabulary: an end-effector target, a gripper command, \code{locate}, \code{pick}, \code{place}, the learned policy, an observation request, a wait, or give-up.

\section{Example Execution Log}
\label{app:log}

A handover, the common case. The first program only looks. The second calls \code{start}; the learned policy then runs to the end of the episode, and the arms return to the start pose. No later program moves them.

\begin{lstlisting}[language=hpTrace]
HIGH   instruction and the three camera images
LOW    list_policies(); locate("white bowl")          # looking is allowed before start
HIGH   the scene measured again, objects outlined
LOW    start("C", "nesting bowls")                    # the policy keeps the task
LOW    run_policy("simate") until the episode's wall time, or until the arms stall
       later motions in this program are refused
HIGH   finish(); both arms return to the start pose
\end{lstlisting}

\section{Additional Robot Results}
\label{app:robot}

All harness rows and costs in Tables~\ref{tab:leaderboard} and~\ref{tab:paired} are \fast{} results. The compiled skill-program \maxmode{} ceiling (\code{HarnessTree (arx\_x5)}, seed~3 across all 34 non-Open tasks, PR~\#266) is summarized in Tables~\ref{tab:main} and~\ref{tab:maxdims}: it reaches 72.12 Score / 64.58\% SR (Generalization 67.57 / 62.33\%, Precision 72.22 / 69.25\%, Long-Horizon 74.12 / 52.75\%, Memory 74.55 / 74.00\%), against 45.35 / 37.95\% for \fast{} across the same four dimensions.

Table~\ref{tab:leaderboard} places the full RoboDojo protocol among the leaderboard entries, and Table~\ref{tab:paired} gives the paired comparison of Sec.~\ref{sec:main} by dimension. Per-task results are in App.~\ref{app:pertask}. On the robot comparison subset (Table~\ref{tab:ladder}), R1 uses 5.5 model calls and \$0.012 per episode, R2 20.3 calls and \$0.066, and R4 3.3 calls and \$0.006. Our row of Table~\ref{tab:leaderboard} is seed 0 of the full protocol. Simate-beta is the leaderboard of 2026-10-14; the maintainers' scores average three packs on their hardware.

{
\scriptsize
\setlength{\tabcolsep}{3pt}
\setlength{\LTcapwidth}{\linewidth}
\begin{longtable}{@{}L{0.27\linewidth}rrrrrr@{}}
\caption{\textbf{The full RoboDojo protocol places \ours{} \fast{} alongside learned and agent policies.} The harness row is \fast{}, not \maxmode{}. Cells report Score/SR (\%) and the second panel gives type, scope (Robot: robot-only; General: also operates computers), and per-episode calls and cost, with baselines from the 2026-10-14 leaderboard; $^\dagger$ uses 10 rather than 50 episodes per task and $^\ddagger$ is a cost estimated by the authors from token counts.}
\label{tab:leaderboard}\\
\toprule
Method & \makecell{General-\\ization} & Precision & \makecell{Long-\\Horizon} & Memory & Open & Average \\
\midrule
\endfirsthead
\multicolumn{7}{@{}l}{\textit{Table \thetable{} continued}} \\
\toprule
Method & \makecell{General-\\ization} & Precision & \makecell{Long-\\Horizon} & Memory & Open & Average \\
\midrule
\endhead
\midrule
\multicolumn{7}{r@{}}{\textit{Continued on the next page}} \\
\endfoot
\bottomrule
\endlastfoot
\multicolumn{7}{@{}l}{\emph{(a) Score / SR (\%); each cell lists Score above SR}} \\
VPP2 & \makecell{36.38\\29.50} & \makecell{43.03\\35.17} & \makecell{56.28\\37.00} & \makecell{56.01\\55.56} & \makecell{4.61\\4.08} & \makecell{39.26\\32.26} \\
Awomo-0.5 & \makecell{30.31\\23.84} & \makecell{39.65\\33.50} & \makecell{40.36\\26.75} & \makecell{42.27\\41.22} & \makecell{24.09\\22.92} & \makecell{35.34\\29.64} \\
Simate-beta & \makecell{35.09\\27.95} & \makecell{34.35\\26.92} & \makecell{57.84\\43.42} & \makecell{33.33\\33.00} & \makecell{9.12\\8.50} & \makecell{33.95\\27.96} \\
Rex-M1 Preview & \makecell{34.05\\26.05} & \makecell{32.82\\23.83} & \makecell{46.89\\33.00} & \makecell{48.53\\48.22} & \makecell{6.67\\6.08} & \makecell{33.79\\27.44} \\
DM0.5 & \makecell{15.77\\10.95} & \makecell{24.82\\16.75} & \makecell{33.70\\19.50} & \makecell{47.74\\47.44} & \makecell{2.43\\2.08} & \makecell{24.90\\19.34} \\
GalaxeaVLA G0.5 & \makecell{18.46\\12.83} & \makecell{28.25\\20.42} & \makecell{44.12\\32.25} & \makecell{8.61\\7.33} & \makecell{1.73\\1.58} & \makecell{20.23\\14.88} \\
Xiaomi-Robotics-1 & \makecell{23.54\\17.00} & \makecell{26.69\\18.83} & \makecell{38.39\\23.67} & \makecell{7.81\\6.56} & \makecell{3.94\\3.58} & \makecell{20.07\\13.93} \\
OpenWAM-$\alpha$ & \makecell{20.71\\14.83} & \makecell{18.45\\9.25} & \makecell{34.93\\25.33} & \makecell{10.41\\9.11} & \makecell{1.41\\1.08} & \makecell{17.18\\11.92} \\
$\pi_{0.5}$ & \makecell{13.38\\8.17} & \makecell{12.40\\5.50} & \makecell{23.54\\14.67} & \makecell{5.89\\4.67} & \makecell{1.98\\1.67} & \makecell{11.44\\6.93} \\
RoboProbe, GPT-6-Astra & \makecell{33.36\\30.50} & \makecell{12.65\\4.00} & \makecell{21.45\\8.25} & \makecell{43.04\\38.67} & \makecell{34.36\\31.00} & \makecell{28.97\\22.48} \\
RoboProbe, DeepSeek-Flash$^\dagger$ & \makecell{2.42\\1.67} & \makecell{1.75\\0.00} & \makecell{2.12\\0.00} & \makecell{2.17\\1.67} & \makecell{6.50\\6.25} & \makecell{2.99\\1.92} \\
PhysicalRSI & \makecell{21.30\\15.62} & \makecell{38.05\\32.50} & \makecell{46.37\\37.33} & \makecell{46.74\\46.56} & \makecell{28.88\\24.92} & \makecell{36.27\\31.38} \\
EmbodiedEvo & \makecell{35.22\\30.83} & \makecell{25.15\\16.25} & \makecell{33.83\\21.75} & \makecell{79.40\\76.67} & \makecell{51.81\\49.25} & \makecell{45.08\\38.95} \\
\oursrow\textbf{\ours{} \fast{}} & \makecell{36.69\\29.05} & \makecell{37.02\\29.75} & \makecell{59.81\\45.42} & \makecell{47.89\\47.56} & \makecell{16.54\\15.92} & \makecell{39.59\\33.54} \\
\midrule
\emph{Human teleoperation} & \makecell{90.05\\87.83} & \makecell{68.06\\64.00} & \makecell{83.63\\74.25} & \makecell{75.25\\74.33} & \makecell{85.13\\79.75} & \makecell{80.42\\76.03} \\
\midrule
\multicolumn{7}{@{}l}{\emph{(b) Type, scope, model calls, and cost per episode}} \\
\multicolumn{7}{@{}l}{\emph{\ours{} \fast{} uses DeepSeek V4.1 Flash + Simate-beta.}} \\
Method & \multicolumn{2}{l}{Type} & Scope & Calls & \multicolumn{2}{r@{}}{Cost (\$)} \\
\midrule
VPP2 & \multicolumn{2}{l}{WAM} & Robot & -- & \multicolumn{2}{r@{}}{--} \\
Awomo-0.5 & \multicolumn{2}{l}{WAM} & Robot & -- & \multicolumn{2}{r@{}}{--} \\
Simate-beta & \multicolumn{2}{l}{VLA} & Robot & -- & \multicolumn{2}{r@{}}{--} \\
Rex-M1 Preview & \multicolumn{2}{l}{VLA} & Robot & -- & \multicolumn{2}{r@{}}{--} \\
DM0.5 & \multicolumn{2}{l}{VLA} & Robot & -- & \multicolumn{2}{r@{}}{--} \\
GalaxeaVLA G0.5 & \multicolumn{2}{l}{VLA} & Robot & -- & \multicolumn{2}{r@{}}{--} \\
Xiaomi-Robotics-1 & \multicolumn{2}{l}{VLA} & Robot & -- & \multicolumn{2}{r@{}}{--} \\
OpenWAM-$\alpha$ & \multicolumn{2}{l}{WAM} & Robot & -- & \multicolumn{2}{r@{}}{--} \\
$\pi_{0.5}$ & \multicolumn{2}{l}{VLA} & Robot & -- & \multicolumn{2}{r@{}}{--} \\
RoboProbe, GPT-6-Astra & \multicolumn{2}{l}{Agent} & Robot & $\le$100 & \multicolumn{2}{r@{}}{--} \\
RoboProbe, DeepSeek-Flash$^\dagger$ & \multicolumn{2}{l}{Agent} & Robot & $\le$100 & \multicolumn{2}{r@{}}{--} \\
PhysicalRSI & \multicolumn{2}{l}{Agent + VLA} & Robot & -- & \multicolumn{2}{r@{}}{--} \\
EmbodiedEvo & \multicolumn{2}{l}{Agent} & Robot & -- & \multicolumn{2}{r@{}}{5.73$^\ddagger$} \\
\oursrow\textbf{\ours{} \fast{}} & \multicolumn{2}{l}{Agent + VLA} & General & 3.3 & \multicolumn{2}{r@{}}{0.006} \\
\emph{Human teleoperation} & \multicolumn{2}{l}{--} & -- & -- & \multicolumn{2}{r@{}}{--} \\
\end{longtable}
}

\begin{table}[htbp]
\centering
\caption{\textbf{\fast{} gains over Simate-beta in every RoboDojo dimension.} This \fast{} paired comparison uses our full-protocol seed 0 and the 2026-10-14 leaderboard baseline; calls and cost are per episode.}
\label{tab:paired}
\scriptsize
\setlength{\tabcolsep}{2.2pt}
\begin{tabular*}{\columnwidth}{@{\extracolsep{\fill}}lcccccccc@{}}
\toprule
 & Gen. & Prec. & Long & Mem. & Open & Avg. & Calls & Cost (\$) \\
\midrule
Simate-beta & 35.09 & 34.35 & 57.84 & 33.33 & 9.12 & 33.95 & 0 & 0 \\
\oursrow \fast{} & 36.69 & 37.02 & 59.81 & 47.89 & 16.54 & 39.59 & 3.3 & 0.006 \\
\midrule
$\Delta$ & +1.60 & +2.67 & +1.97 & +14.56 & +7.42 & +5.64 & & \\
\bottomrule
\end{tabular*}
\end{table}

\section{Per-Task RoboDojo Results}
\label{app:pertask}

Tables~\ref{tab:pertask} and~\ref{tab:paired-pertask} report \fast{} results with Simate-beta; Tables~\ref{tab:max-gen-split} and~\ref{tab:max-pertask} report the updated \maxmode{} (\code{HarnessTree (arx\_x5)}, seed~3) Generalization Standard-vs.-Random split and all 34 non-Open tasks.

Table~\ref{tab:pertask} lists the score of every task under the full protocol for \fast{}. Table~\ref{tab:paired-pertask} lists \ours{} \fast{} against the official Simate-beta score on each task (Table~\ref{tab:paired}).

\FloatBarrier
\input{sections/pertask_table}

\input{sections/paired_table}

\FloatBarrier
\input{sections/max_pertask_table}

\section{Safety and Reproducibility Tests}
\label{app:tests}

Property-based tests generate random and adversarial command sequences, including outputs of faulty controllers and learned policies, and verify that the shield never forwards a violating command and forwards every other command unchanged. Fault-injection tests verify that sensor dropouts and bridge disconnections stop the robot. Reactive-layer tests verify that guards and controllers that exceed their budget or attempt forbidden operations are stopped. End-to-end replay tests with recorded model responses and observation traces check every code change without hardware. Table~\ref{tab:safety} collects the results summarized in Sec.~\ref{sec:safety}.

\begin{table}[htbp]
\centering
\caption{\textbf{The reject-only shield forwards no invalid command and alters no valid one in tests.} Rows give property and fault-injection tests, the performance cost of the earlier command-altering shield, and blocked desktop inputs across OSWorld runs.}
\label{tab:safety}
\footnotesize
\setlength{\tabcolsep}{3pt}
\begin{tabular*}{\columnwidth}{@{\extracolsep{\fill}}lr@{}}
\toprule
Property tests: commands generated & 50{,}049 \\
\quad invalid commands forwarded & 0 \\
\quad valid commands changed & 0 \\
Fault injection: scenarios / robot stopped & 4 / 4 \\
\midrule
G0.5 alone, 7 development tasks: no shield & 46.4 \\
\quad earlier shield (velocity and acceleration bounds) & 17.1 \\
\quad current shield (rejects only) & 47.2 \\
\midrule
Rejections per 1{,}000 commands, robot simulation & not aggregated \\
Input steps blocked, OSWorld (\ours{}) & 61 / 13{,}939 \\
Input steps blocked, OSWorld 2.1 (\ours{}, two runs) & 202 / 23{,}100 \\
\bottomrule
\end{tabular*}
\end{table}

\section{Extending the Platform}
\label{app:extend}

Table~\ref{tab:extend} counts what each kind of extension takes. The Piper embodiments and the desktop computer embodiment were added this way without modifying harness code.

\begin{table}[htbp]
\centering
\caption{\textbf{Existing extension points add components without changing harness code.} Rows count the files and non-comment lines needed for each part.}
\label{tab:extend}
\footnotesize
\setlength{\tabcolsep}{3pt}
\begin{tabularx}{\linewidth}{@{}X L{0.23\linewidth}ccc@{}}
\toprule
Part & Added as & Files & Lines & \makecell{Harness\\changed} \\
\midrule
Language model & model file & 1 & 4--7 & 0 \\
Learned policy (VLA, WAM) & service manifest & 1 & 20--55 & 0 \\
GUI action model & service manifest & 1 & 42 & 0 \\
Perception model & service manifest & 1 & 14 & 0 \\
Robot embodiment & embodiment profile & 1 & 45 & 0 \\
Benchmark & worker adapter & 2 & 360 & 0 \\
MCP tool server & service manifest & 1 & 9 & 0 \\
Computers (a new kind of embodiment) & profile, worker, skills & 14 & 1187 & 0 \\
\bottomrule
\end{tabularx}
\end{table}

\section{Computer Benchmarks}
\label{app:computer}

\textbf{OSWorld subset.} 

\begin{table}[htbp]
\centering
\small
\caption{OSWorld success by domain (test\_nogdrive, 361 tasks: 20 development and 341 held-out; one run each). Cells give the summed task reward and, in parentheses, the share of the domain's tasks. L1: GUI-Owl-1.5-32B alone; R2: programs without learned skills; R4: The Harness (Fast), with GUI-Owl-1.5-32B as a learned skill.}
\label{tab:osworld-domains}
\begin{tabular}{lrrrr}
\toprule
Domain & $n$ & GUI-Owl alone (L1) & Programs (R2) & The Harness (R4) \\
\midrule
Chrome              & 46 & 25.0 (54\%) & 26.0 (56\%) & \textbf{30.0 (65\%)} \\
GIMP                & 26 & 13.0 (50\%) & \textbf{17.0 (65\%)} & 14.0 (54\%) \\
LibreOffice Calc    & 47 & 20.0 (43\%) & \textbf{24.0 (51\%)} & 21.0 (45\%) \\
LibreOffice Impress & 47 & 21.0 (45\%) & \textbf{24.0 (51\%)} & 21.9 (47\%) \\
LibreOffice Writer  & 23 & 14.0 (61\%) & 13.0 (57\%) & \textbf{17.0 (74\%)} \\
Multi-application   & 93 & 27.8 (30\%) & 39.2 (42\%) & \textbf{46.7 (50\%)} \\
OS                  & 24 & 15.0 (62\%) & \textbf{22.0 (92\%)} & \textbf{22.0 (92\%)} \\
Thunderbird         & 15 & \textbf{12.0 (80\%)} & 10.0 (67\%) & 9.0 (60\%) \\
VLC                 & 17 & 7.8 (46\%) & 11.3 (67\%) & \textbf{11.8 (69\%)} \\
VS Code             & 23 & 12.0 (52\%) & 18.0 (78\%) & \textbf{21.0 (91\%)} \\
\midrule
Development         & 20  & 10.9 (54\%)  & 10.8 (54\%)  & \textbf{13.8 (69\%)} \\
Held-out            & 341 & 156.6 (46\%) & 193.7 (57\%) & \textbf{200.5 (59\%)} \\
\midrule
All                 & 361 & 167.5 (46.4\%) & 204.5 (56.6\%) & \textbf{214.3 (59.4\%)} \\
\bottomrule
\end{tabular}
\end{table}

\textbf{Computer embodiment and prompts.} The desktop embodiment configures the Ubuntu virtual machine screen, pointer and keyboard input devices, directory and domain scope, and reject-only safety rules in an embodiment profile (Table~\ref{tab:extend}), exposing shell, file, application, and GUI-grounding skills to the same Python execution loop.

\section{Minecraft Full-Game Run Details (\code{f193})}
\label{app:minecraft}
Run \code{f193} was executed on Minecraft Java Edition 1.16.1 (Easy) on an unseen world seed (\code{4103040343007622242}) with Claude Fable 5.2 (medium reasoning effort), starting from 49 notes, 12 skills (13 at completion), and a 20-node reflex tree organized under four top-level branches (\code{eat}, \code{ow}, \code{nether}, \code{end}). The run completed in 46\,min 02\,s with 0 deaths and 0 game commands, using 128 total model calls (118 in-world; 28.13M input tokens, 42.3k output tokens; \$14.40 turn cost / \$13.00 reply sum). The reflex tree ticked at a median 47.0\,ms period (50\,ms target; 58{,}829 ticks, 113 late) and fired 33 times: \code{eat} (18 activations, 25.4\,s, median latency 0.001\,s), \code{e\_fball} (7 activations, 15.7\,s, 0.001\,s), \code{melee} (4 activations, 14.4\,s, 0.477\,s), \code{shot} (3 activations, 10.3\,s, 4.8\,s while queued behind higher-priority nodes), and \code{end} (1 activation, 0.1\,s, 2.52\,s). Over the 2{,}767.75\,s run, model-written programs ran for 2{,}602.6\,s (94.0\%), reflexes acted for 64.6\,s (2.3\%), and model replies spanned 418.3\,s (15.1\%, overlapping with active program execution).

\section{Learning from Past Episodes}
\label{app:rsi}

All weak-start, candidate-validation, and frozen-library results below are \fast{} ablations, retaining the \fast{} models, learned policy, and call budget. They do not evaluate \maxmode{}.

\textbf{Weak start.} The weak harness keeps the agent's language model, skills, services, and runtime. Its prompt keeps the reply format, the frames, and the API: every call's signature and what it does. It leaves out the method, the rules, the advice inside the API descriptions, the strategy step, and the learned policy's capability description, which becomes ``a learned visuomotor policy'' (10k characters of prompt against 31k). Calibrated on layouts 0--3 of pack~0 against the full agent on those same layouts, it scored 0 against 87.5 on \code{make\_toast} (it never handed the task to the policy), 0 against 100 on \code{press\_by\_number}, and 50 against 75 on \code{general\_pickup}. On \code{arrange\_largest\_number} and \code{solve\_equation} it scored higher than the full agent on these four layouts, and on \code{swap\_blocks} both scored 0. The full-protocol means are a different comparison (Table~\ref{tab:pertask}).

\textbf{Growing the library.} After each exploration episode that took a step, the main model, at temperature 0.3, proposes at most one candidate: a note for the system prompt (at most 600 characters), a memory entry that programs can recall (at most 1{,}200), a skill, or a guard or controller. It is asked first for additions that change what the agent does, such as which skill or strategy suits a kind of task, keyed to the kind of task its instruction describes and never to a task name or layout. Code must parse and define exactly one public function with a docstring. Each round validates at most two candidates. A candidate runs on the layouts its parent library settled on and is kept if it adds at least two successes on six paired layouts; layouts that do not settle are replaced by spares, and an episode whose simulator hung before its first step runs again on a restarted simulator. The library's version is the hash of every entry it uses; the runtime refuses to run an episode if the library changed after the configuration was loaded. 

\textbf{The frozen library.} Three rounds on three tasks validated 18 candidates and kept one, a note proposed after a \code{make\_toast} episode (gain $+0.67$ on six validation layouts):
\begin{quote}\small
\code{run\_policy(name, instruction)} hands the entire episode to the learned policy; it does not return control, so call it before burning many turns on trial and error, not after. Use your own skills when the task is pick-and-place of free objects you can locate with \code{locate()} or \code{segment\_text()}. Switch to \code{run\_policy} early when the task needs precise insertion into a receptacle or slot (toaster, drawer, socket) that \code{segment\_text} cannot localize and \code{release(into=...)} fails with ``could not get above the spot''; pixel-probing for the opening rarely converges.
\end{quote}
The candidates rejected on \code{press\_by\_number} were general advice (read the task's parameters before acting, check counted actions, treat verification as a gate), none of which changed a score.

\section{Cost Accounting}
\label{app:cost}

Cost per episode is the sum, over every model call of every role, of the provider-reported input, cached-input, and output tokens times the provider's published prices at the time of the run. It excludes the GPU time of learned policies and perception servers, which run on our own hardware. Costs reported for other agents are taken from their papers.

%% file: sections/pertask_table.tex
{
\scriptsize
\setlength{\tabcolsep}{3pt}
\setlength{\LTcapwidth}{\linewidth}
\begin{longtable}{@{}L{0.33\linewidth}rrrrrr@{}}
\caption{\textbf{All RoboDojo tasks remain visible in the \fast{} full-protocol comparison.} The harness column contains \fast{}, not \maxmode{} results. Score uses the 2026-10-14 leaderboard baselines (including Simate-beta), GPT-6-Astra acting directly through RoboProbe~\citep{zhang2026roboprobe}, and our seed 0 (App.~\ref{app:robot}); Generalization averages standard and randomized scenes.}
\label{tab:pertask}\\
\toprule
Task & \makecell{Simate-\\beta} & VPP2 & \makecell{GPT-6-\\Astra} & PhysicalRSI & EmbodiedEvo & \fast{} \\
\midrule
\endfirsthead
\multicolumn{7}{@{}l}{\textit{Table \thetable{} continued}} \\
\toprule
Task & \makecell{Simate-\\beta} & VPP2 & \makecell{GPT-6-\\Astra} & PhysicalRSI & EmbodiedEvo & \fast{} \\
\midrule
\endhead
\midrule
\multicolumn{7}{r@{}}{\textit{Continued on the next page}} \\
\endfoot
\bottomrule
\endlastfoot
\multicolumn{7}{@{}l}{\emph{Generalization}} \\
\code{stack\_bowls} & 77.97 & 55.60 & 66.50 & 44.23 & 59.90 & 77.97 \\
\code{push\_T} & 0.00 & 1.33 & 60.00 & 32.66 & 86.00 & 0.00 \\
\code{pack\_objects\_into\_box} & 46.63 & 30.43 & 11.60 & 20.67 & 14.10 & 46.63 \\
\code{fold\_clothes} & 80.40 & 70.80 & 76.40 & 46.13 & 85.20 & 80.40 \\
\code{hang\_mugs} & 12.50 & 43.87 & 0.90 & 5.40 & 7.10 & 12.50 \\
\code{sweep\_blocks} & 2.67 & 10.66 & 4.00 & 0.00 & 2.00 & 2.67 \\
\code{pour\_liquid\_into\_cup} & 55.33 & 50.00 & 4.00 & 51.33 & 26.00 & 55.33 \\
\code{make\_toast} & 14.00 & 50.00 & 0.50 & 5.33 & 5.00 & 14.00 \\
\code{arrange\_largest\_number} & 11.40 & 8.30 & 68.70 & 18.17 & 48.30 & 25.30 \\
\code{sort\_nesting\_dolls\_by\_size} & 16.66 & 18.67 & 18.00 & 8.00 & 14.00 & 16.66 \\
\code{store\_laptop\_and\_headphones} & 53.87 & 45.34 & 1.60 & 13.07 & 2.80 & 59.20 \\
\code{stack\_blocks} & 49.56 & 51.67 & 88.10 & 10.66 & 72.20 & 49.56 \\
\midrule
\multicolumn{7}{@{}l}{\emph{Precision}} \\
\code{fasten\_screws} & 40.93 & 63.67 & 36.40 & 7.60 & 55.60 & 48.00 \\
\code{insert\_tubes} & 41.20 & 82.93 & 6.00 & 78.93 & 46.00 & 42.40 \\
\code{plug\_in\_charger} & 29.33 & 16.67 & 0.00 & 30.67 & 6.00 & 29.33 \\
\code{pour\_balls\_into\_vase} & 45.33 & 60.67 & 4.00 & 38.67 & 22.00 & 58.00 \\
\code{play\_Xylophone} & 3.33 & 0.00 & 8.00 & 0.67 & 10.00 & 3.33 \\
\code{deposit\_coin} & 16.40 & 26.13 & 16.00 & 62.27 & 37.60 & 16.80 \\
\code{insert\_key} & 10.90 & 15.00 & 14.40 & 48.43 & 15.00 & 10.90 \\
\code{build\_tower} & 87.40 & 79.20 & 16.40 & 37.13 & 9.00 & 87.40 \\
\midrule
\multicolumn{7}{@{}l}{\emph{Long-Horizon}} \\
\code{put\_bottles\_into\_dustbin} & 100.00 & 96.50 & 35.30 & 83.70 & 71.20 & 100.00 \\
\code{play\_tic\_tac\_toe} & 86.27 & 45.57 & 10.70 & 98.33 & 100.00 & 86.27 \\
\code{classify\_objects} & 61.63 & 61.63 & 69.00 & 55.83 & 35.50 & 69.30 \\
\code{fill\_pen\_holder} & 50.37 & 50.07 & 5.00 & 21.87 & 0.90 & 58.50 \\
\code{fill\_egg\_holder} & 16.60 & 10.23 & 5.50 & 1.90 & 15.80 & 16.60 \\
\code{organize\_table} & 71.83 & 63.17 & 39.50 & 27.33 & 35.00 & 71.83 \\
\code{play\_stacking\_toy} & 0.00 & 44.40 & 6.60 & 0.00 & 12.20 & 0.00 \\
\code{make\_kong} & 76.00 & 78.67 & 0.00 & 82.00 & 0.00 & 76.00 \\
\midrule
\multicolumn{7}{@{}l}{\emph{Memory}} \\
\code{cover\_blocks} & 100.00 & 100.00 & 49.30 & 100.00 & 84.60 & 100.00 \\
\code{match\_and\_pick\_from\_conveyor} & 56.00 & 86.00 & 62.00 & 7.33 & 60.00 & 56.00 \\
\code{swap\_T} & 0.00 & 25.33 & 18.00 & 92.67 & 88.00 & 0.00 \\
\code{press\_by\_number} & 0.67 & 96.00 & 70.00 & 79.33 & 88.00 & 88.00 \\
\code{imitate\_sorting\_sequence} & 4.67 & 2.73 & 58.90 & 1.10 & 75.80 & 4.67 \\
\code{swap\_blocks} & 38.67 & 26.00 & 0.00 & 0.00 & 80.00 & 38.67 \\
\midrule
\multicolumn{7}{@{}l}{\emph{Open}} \\
\code{align\_blocks} & 0.00 & 0.00 & 50.00 & 86.00 & 98.00 & 0.00 \\
\code{solve\_equation} & 0.00 & 0.00 & 40.00 & 60.00 & 70.00 & 46.00 \\
\code{stack\_blocks\_by\_language} & 17.33 & 13.60 & 48.00 & 0.00 & 51.60 & 22.00 \\
\code{general\_pickup} & 49.33 & 18.00 & 84.00 & 47.33 & 84.00 & 58.00 \\
\code{classify\_objects\_by\_language} & 6.00 & 5.27 & 46.00 & 20.93 & 58.00 & 6.00 \\
\code{pick\_from\_conveyor\_by\_image} & 0.00 & 0.00 & 4.00 & 0.00 & 52.00 & 0.00 \\
\code{store\_tools\_in\_toolbox} & 0.33 & 0.00 & 2.50 & 6.67 & 0.50 & 0.33 \\
\code{pour\_by\_language} & 0.00 & 0.00 & 0.40 & 10.13 & 0.40 & 0.00 \\
\end{longtable}
}

%% file: sections/paired_table.tex
{
\footnotesize
\setlength{\tabcolsep}{4pt}
\setlength{\LTcapwidth}{\linewidth}
\begin{longtable}{@{}L{0.68\linewidth}rr@{}}
\caption{\textbf{\fast{} improves over Simate-beta on the full-protocol average.} These are \fast{} paired per-task results, not \maxmode{} results. Full-protocol Score (\%) uses the 2026-10-14 Simate-beta leaderboard and our seed 0 (Table~\ref{tab:paired}), with Generalization averaging standard and randomized scenes.}
\label{tab:paired-pertask}\\
\toprule
Task & Simate-beta & \fast{} \\
\midrule
\endfirsthead
\multicolumn{3}{@{}l}{\textit{Table \thetable{} continued}} \\
\toprule
Task & Simate-beta & \fast{} \\
\midrule
\endhead
\midrule
\multicolumn{3}{r@{}}{\textit{Continued on the next page}} \\
\endfoot
\bottomrule
\endlastfoot
\multicolumn{3}{@{}l}{\emph{Generalization}} \\
\code{arrange\_largest\_number} & 11.40 & 25.30 \\
\code{fold\_clothes} & 80.40 & 80.40 \\
\code{hang\_mugs} & 12.50 & 12.50 \\
\code{make\_toast} & 14.00 & 14.00 \\
\code{pack\_objects\_into\_box} & 46.63 & 46.63 \\
\code{pour\_liquid\_into\_cup} & 55.33 & 55.33 \\
\code{push\_T} & 0.00 & 0.00 \\
\code{sort\_nesting\_dolls\_by\_size} & 16.66 & 16.66 \\
\code{stack\_blocks} & 49.56 & 49.56 \\
\code{stack\_bowls} & 77.97 & 77.97 \\
\code{store\_laptop\_and\_headphones} & 53.87 & 59.20 \\
\code{sweep\_blocks} & 2.67 & 2.67 \\
\midrule
\multicolumn{3}{@{}l}{\emph{Precision}} \\
\code{build\_tower} & 87.40 & 87.40 \\
\code{deposit\_coin} & 16.40 & 16.80 \\
\code{fasten\_screws} & 40.93 & 48.00 \\
\code{insert\_key} & 10.90 & 10.90 \\
\code{insert\_tubes} & 41.20 & 42.40 \\
\code{play\_Xylophone} & 3.33 & 3.33 \\
\code{plug\_in\_charger} & 29.33 & 29.33 \\
\code{pour\_balls\_into\_vase} & 45.33 & 58.00 \\
\midrule
\multicolumn{3}{@{}l}{\emph{Long-Horizon}} \\
\code{classify\_objects} & 61.63 & 69.30 \\
\code{fill\_egg\_holder} & 16.60 & 16.60 \\
\code{fill\_pen\_holder} & 50.37 & 58.50 \\
\code{make\_kong} & 76.00 & 76.00 \\
\code{organize\_table} & 71.83 & 71.83 \\
\code{play\_stacking\_toy} & 0.00 & 0.00 \\
\code{play\_tic\_tac\_toe} & 86.27 & 86.27 \\
\code{put\_bottles\_into\_dustbin} & 100.00 & 100.00 \\
\midrule
\multicolumn{3}{@{}l}{\emph{Memory}} \\
\code{cover\_blocks} & 100.00 & 100.00 \\
\code{imitate\_sorting\_sequence} & 4.67 & 4.67 \\
\code{match\_and\_pick\_from\_conveyor} & 56.00 & 56.00 \\
\code{press\_by\_number} & 0.67 & 88.00 \\
\code{swap\_T} & 0.00 & 0.00 \\
\code{swap\_blocks} & 38.67 & 38.67 \\
\midrule
\multicolumn{3}{@{}l}{\emph{Open}} \\
\code{align\_blocks} & 0.00 & 0.00 \\
\code{classify\_objects\_by\_language} & 6.00 & 6.00 \\
\code{general\_pickup} & 49.33 & 58.00 \\
\code{pick\_from\_conveyor\_by\_image} & 0.00 & 0.00 \\
\code{pour\_by\_language} & 0.00 & 0.00 \\
\code{solve\_equation} & 0.00 & 46.00 \\
\code{stack\_blocks\_by\_language} & 17.33 & 22.00 \\
\code{store\_tools\_in\_toolbox} & 0.33 & 0.33 \\
\end{longtable}
}

%% file: sections/max_pertask_table.tex
\begingroup
\scriptsize
\setlength{\tabcolsep}{4pt}
\setlength{\LTcapwidth}{\linewidth}
\begin{longtable}{@{}lrrrr@{}}
\caption{\textbf{\maxmode{} (seed~3) Generalization split: Standard vs.\ Random (25 episodes each).} Each of the 12 Generalization tasks is shown on its standard split and its \code{\_random} sibling ($\Delta = \text{Random} - \text{Standard}$: $-15.33$\,pp SR, $-15.35$ Score). Merged 50-episode scores appear in Table~\ref{tab:max-pertask}.}
\label{tab:max-gen-split}\\
\toprule
Task & \makecell{Standard\\SR (\%)} & \makecell{Standard\\Score} & \makecell{Random\\SR (\%)} & \makecell{Random\\Score} \\
\midrule
\endfirsthead
\multicolumn{5}{@{}l}{\textit{Table \thetable{} continued}} \\
\toprule
Task & \makecell{Standard\\SR (\%)} & \makecell{Standard\\Score} & \makecell{Random\\SR (\%)} & \makecell{Random\\Score} \\
\midrule
\endhead
\midrule
\multicolumn{5}{r@{}}{\textit{Continued on the next page}} \\
\endfoot
\bottomrule
\endlastfoot
\code{arrange\_largest\_number} & 100 & 100.00 & 64 & 66.40 \\
\code{fold\_clothes} & 92 & 93.60 & 88 & 90.40 \\
\code{hang\_mugs} & 20 & 43.20 & 32 & 47.00 \\
\code{make\_toast} & 28 & 29.00 & 4 & 7.00 \\
\code{pack\_objects\_into\_box} & 64 & 76.40 & 40 & 63.40 \\
\code{pour\_liquid\_into\_cup} & 100 & 100.00 & 80 & 80.00 \\
\code{push\_T} & 100 & 100.00 & 100 & 100.00 \\
\code{sort\_nesting\_dolls\_by\_size} & 48 & 48.00 & 24 & 24.00 \\
\code{stack\_blocks} & 100 & 100.00 & 92 & 93.20 \\
\code{stack\_bowls} & 84 & 86.40 & 76 & 77.80 \\
\code{store\_laptop\_and\_headphones} & 20 & 42.40 & 0 & 13.60 \\
\code{sweep\_blocks} & 84 & 84.00 & 56 & 56.00 \\
\midrule
\oursrow\textbf{Average (12 tasks)} & \textbf{70.00} & \textbf{75.25} & \textbf{54.67} & \textbf{59.90} \\
\textbf{$\Delta$ (Random $-$ Standard)} & \multicolumn{2}{r}{$-15.33$\,pp SR} & \multicolumn{2}{r@{}}{$-15.35$ Score} \\
\end{longtable}
\endgroup

\begingroup
\scriptsize
\setlength{\tabcolsep}{5pt}
\setlength{\LTcapwidth}{\linewidth}
\begin{longtable}{@{}lrr@{}}
\caption{\textbf{\maxmode{} (seed~3) per-task results across all 34 non-Open RoboDojo tasks.} Progress is 100\% (34 non-Open tasks $\times$ 1 seed, seed~3). Generalization tasks merge the 25-episode Standard and Random splits (50 episodes total). Both the unweighted per-task mean (63.8\% SR / 71.44 Score) and the 4-dimension macro average (64.58\% SR / 72.12 Score; Table~\ref{tab:maxdims}) are reported at the bottom.}
\label{tab:max-pertask}\\
\toprule
Task & Seed 3 SR (\%) & Seed 3 Score \\
\midrule
\endfirsthead
\multicolumn{3}{@{}l}{\textit{Table \thetable{} continued}} \\
\toprule
Task & Seed 3 SR (\%) & Seed 3 Score \\
\midrule
\endhead
\midrule
\multicolumn{3}{r@{}}{\textit{Continued on the next page}} \\
\endfoot
\bottomrule
\endlastfoot
\code{arrange\_largest\_number} & 82 & 83.20 \\
\code{build\_tower} & 100 & 100.00 \\
\code{classify\_objects} & 92 & 95.20 \\
\code{cover\_blocks} & 100 & 100.00 \\
\code{deposit\_coin} & 98 & 98.40 \\
\code{fasten\_screws} & 90 & 95.00 \\
\code{fill\_egg\_holder} & 30 & 54.10 \\
\code{fill\_pen\_holder} & 12 & 28.10 \\
\code{fold\_clothes} & 90 & 92.00 \\
\code{hang\_mugs} & 26 & 45.10 \\
\code{imitate\_sorting\_sequence} & 28 & 31.30 \\
\code{insert\_key} & 0 & 14.40 \\
\code{insert\_tubes} & 90 & 94.00 \\
\code{make\_kong} & 100 & 100.00 \\
\code{make\_toast} & 16 & 18.00 \\
\code{match\_and\_pick\_from\_conveyor} & 90 & 90.00 \\
\code{organize\_table} & 0 & 70.00 \\
\code{pack\_objects\_into\_box} & 52 & 69.90 \\
\code{play\_Xylophone} & 0 & 0.00 \\
\code{play\_stacking\_toy} & 88 & 94.60 \\
\code{play\_tic\_tac\_toe} & 14 & 60.20 \\
\code{plug\_in\_charger} & 88 & 88.00 \\
\code{pour\_balls\_into\_vase} & 88 & 88.00 \\
\code{pour\_liquid\_into\_cup} & 90 & 90.00 \\
\code{press\_by\_number} & 28 & 28.00 \\
\code{push\_T} & 100 & 100.00 \\
\code{put\_bottles\_into\_dustbin} & 86 & 90.80 \\
\code{sort\_nesting\_dolls\_by\_size} & 36 & 36.00 \\
\code{stack\_blocks} & 96 & 96.60 \\
\code{stack\_bowls} & 80 & 82.10 \\
\code{store\_laptop\_and\_headphones} & 10 & 28.00 \\
\code{swap\_T} & 100 & 100.00 \\
\code{swap\_blocks} & 98 & 98.00 \\
\code{sweep\_blocks} & 70 & 70.00 \\
\midrule
\textbf{Avg (per seed, 34 tasks)} & \textbf{63.8} & \textbf{71.44} \\
\oursrow\textbf{4-Dim Macro Avg (Table~\ref{tab:maxdims})} & \textbf{64.58} & \textbf{72.12} \\
\end{longtable}
\endgroup

%% file: sections/appendix_platform.tex
\section{One Harness, Any Model, Any Embodiment}
\label{sec:platform}

\begin{figure}[htbp]
\centering
\includegraphics[width=0.78\linewidth]{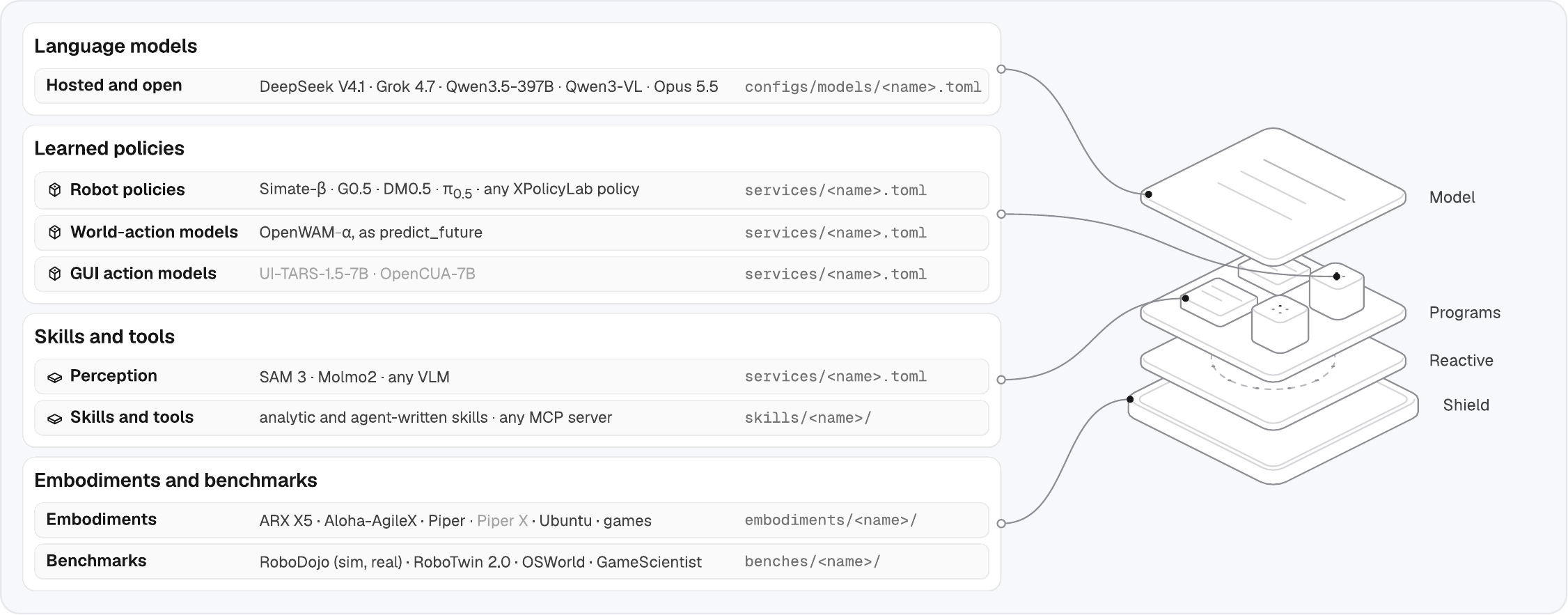}
\caption{\textbf{Models, services, and embodiments plug into the same harness.} Each part is added by the file shown, without changing harness code; grey entries are not yet integrated.}
\label{fig:platform}
\end{figure}

\ours{} separates the harness from everything it runs on. Figure~\ref{fig:platform} shows what is integrated and how each part is added.

\thinparagraph{Model roles.} The model that writes programs, the model that answers questions about images inside programs, and the verifier are roles bound to models in configuration. Any OpenAI-compatible endpoint works, hosted or self-hosted, with its reasoning effort and call budget. Configuration is layered (defaults, model, experiment, command line), and every run records the resolved configuration and its content hash, so a result always names the exact system that produced it.

\thinparagraph{Services.} Every model process is described by one manifest: its kind (policy, world model, segmenter, pointer, VLM, kinematics), protocol, weights, and measured memory. Robot policies run on XPolicyLab's own policy server~\citep{xpolicylab2026}, so any of the more than fifty policies in that ecosystem becomes a \code{run\_policy} skill with one file; GUI action models run on an OpenAI-compatible server and become \code{run\_policy} skills on computers in the same way. A policy's capability description is the only text the agent reads about it. A per-machine deploy file places services on GPUs.

\thinparagraph{Skills, embodiments, and benchmarks.} Skills are packages of code and prompt text that a configuration enables for the embodiments they declare; external tools served over the Model Context Protocol~\citep{anthropic2024mcp} are mounted as skills in the same way. An embodiment profile configures the worker, the skills, and the shield: kinematic groups, cameras, control rate, and safety limits for a robot; screen, input devices, allowed scope, and shield rules for a computer. Benchmarks connect through a small worker protocol (describe, reset, execute, call) that keeps the benchmark's own evaluation inside the worker, hidden from the agent: RoboDojo~\citep{chen2026robodojo} in simulation and OSWorld~\citep{xie2024osworld} in virtual machines. The robot system also exports as an XPolicyLab policy package that official evaluation clients run; our RoboDojo leaderboard entry is that package.

\thinparagraph{Isolation.} Each episode's Python kernel runs in its own namespaces with a fresh workspace and can reach only the model endpoints and policy servers, so programs cannot read simulator state, task files, or evaluator records. On a computer, each episode also starts from a fresh virtual machine or container snapshot.

